%% file: main.tex
\documentclass[10pt,twocolumn,letterpaper]{article}

\usepackage[pagenumbers]{cvpr} %

\input{preamble}

\definecolor{cvprblue}{rgb}{0.21,0.49,0.74}
\usepackage[pagebackref,breaklinks,colorlinks,allcolors=cvprblue]{hyperref}

\title{GenComplete: Scan Completion with Generative Shape Priors}

\author{Yu Chi$^{1}$ \qquad Quan Meng$^{1}$ \qquad Jozef Hladk\'y$^{2}$ \qquad Angela Dai$^{1}$ \qquad Matthias Nie{\ss}ner$^{1}$\\
$^{1}$Technical University of Munich \qquad $^{2}$Huawei Technologies Ltd.\\
{\small\url{https://ychgoaround.github.io/projects/GenComplete/}}
}

\begin{document}
\twocolumn[{%
\renewcommand\twocolumn[1][]{#1}%
\maketitle
\input{sec/0_teaser}
}]
\input{sec/0_abstract}    
\input{sec/1_intro}
\input{sec/2_related_jozefdraft_compact}

\input{sec/3_method}
\input{sec/4_experiments}

\input{sec/5_conclusion}

\section*{Acknowledgements}
Angela Dai was supported by the ERC Starting Grant SpatialSem (101076253).
This work was further supported by the ERC Consolidator Grant \textit{Gen3D} (101171131), by compute resources from the J\"ulich Supercomputing Center under project \textit{MeshFoundation}, and by the Computing Systems Lab, part of the Huawei Technologies Switzerland AG.
We thank Angela Dai for the video voice-over.

{
    \small
    \bibliographystyle{ieeenat_fullname}
    \bibliography{main}
}

\input{sec/X_suppl}  %

\end{document}

%% file: preamble.tex
\newcommand{\todo}[1]{{\color{red}#1}}

\usepackage{xspace}
\newcommand{\ours}{GenComplete\xspace}

%% file: sec/0_teaser.tex
\begin{center}
  \centering
  \includegraphics[width=\textwidth]{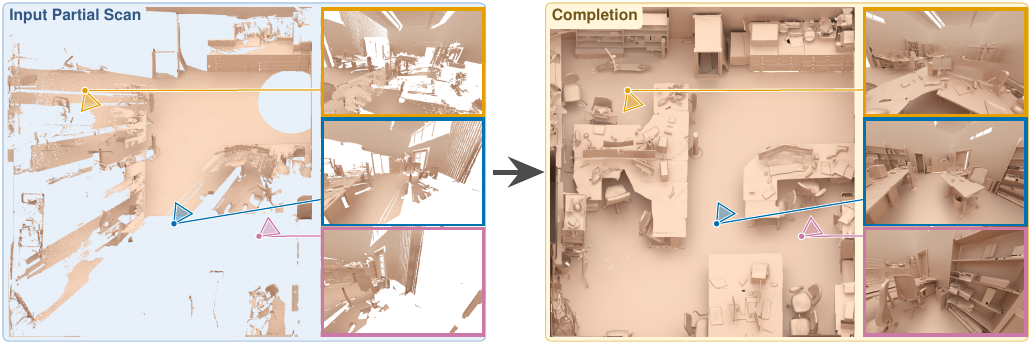}
  \captionof{figure}{\textbf{\ours} completes real-world indoor scans by observation-conditioned generation: it conditions a pretrained 3D generative model on the scan and its occupied, free, and unknown space and on optional posed RGB images.
    Trained only on synthetic scenes, it turns a partial laser scan (left) into a completion (right) that matches the scanned surfaces and fills in what the scanner missed; this example also uses images.
    The framed views are rendered from the cameras marked in the same colors.}
  \label{fig:teaser}
\end{center}

%% file: sec/0_abstract.tex
\begin{abstract}
We present \ours, which uses generative shape priors to complete real-world indoor scans.
We condition a pretrained 3D shape generative model on the scan and its occupied, free, and unknown space, so that the completion matches the scanned surfaces and fills in the rest.
The completion of the unscanned regions is plausible but may not match the real scene, so we further condition on posed RGB images, which often capture these regions.
To improve pixel alignment to the input images, our sub-voxel feature aggregation samples image features at the eight octants of each voxel rather than only at its center.
\ours predicts the missing geometry on ScanNet++ and ARKitScenes more accurately than methods trained on real scans, although we train it only on synthetic scenes.
Compared to the best baseline for each input, it lowers the Chamfer distance by 39\% on laser scans, 29\% on mobile RGB-D scans, and 34\% on feed-forward reconstructions from RGB images.
\end{abstract}

%% file: sec/1_intro.tex
\section{Introduction}
\label{sec:intro}

Digital twins of indoor scenes are used in AR/VR, robotics, and simulation, and they need complete 3D geometry that matches the real scene.
Laser scanners measure surfaces with millimeter accuracy, but only those visible from a few scanning positions.
As a result, surfaces under tables or on cabinets are missing even in carefully captured datasets such as ScanNet++~\cite{yeshwanth2023scannetpp} and ARKitScenes~\cite{baruch2021arkitscenes} (\cref{fig:teaser}).

Scan completion methods predict the missing geometry from the scanned parts of a scene.
Early methods train volumetric networks on synthetic scenes~\cite{song2017sscnet,dai2018scancomplete}, later ones train on incomplete real RGB-D scans with self-supervision~\cite{dai2020sgnn,dai2021spsg}, and recent generative models learn from incomplete real scans~\cite{meng2026seen2scene} or outdoor LiDAR scans~\cite{zhang2024hgca}.
These methods learn a prior from 3D scene data, which is much scarcer than the large collections of 3D assets used to train recent 3D generative models~\cite{xiang2025trellis,trellis2}.
We argue that the prior of a pretrained 3D generative model, conditioned on the scan, can complete real scans better than a prior learned from scene data alone.

To this end, we propose \ours, which formulates scan completion as \emph{observation-conditioned generation} with the 3D generative model TRELLIS.2~\cite{trellis2} (\cref{fig:teaser}).
TRELLIS.2 generates in two stages, first a coarse voxel structure, then the detailed shape.
We encode the scan with each stage's VAE and add it to that stage's tokens.
The generated geometry follows the scanned surfaces and fills in the rest.
However, the surfaces alone cannot distinguish missing geometry from observed empty space.
The scan also divides the scene into occupied space at the scanned surfaces, free space between the scanner and these surfaces, and unknown space that the scanner did not observe~\cite{dai2020sgnn,meng2026seen2scene}.
We give this observation evidence to the first stage, which decides where geometry exists.

In the unscanned regions, a completion from the scan is plausible but may not match the real scene.
RGB images are cheap to capture from many viewpoints and often show what the scanner may not have observed directly.
When posed images are available, we condition both stages on them.
Sampling image features only at the projection of each voxel center~\cite{genrecon} is too coarse to align the geometry with the images at object boundaries.
Our sub-voxel feature aggregation adds semantic and geometric features~\cite{simeoni2025dinov3,kong2026moge3} sampled at the eight octants of each voxel and aggregates them with cross-attention.
Because real scans lack complete ground truth, we train on synthetic rooms~\cite{sage10k} with simulated scans and rendered images.

Mobile RGB-D scans from commodity phones and tablets are much cheaper to capture than laser scans, but they are neither accurate nor complete.
Their LiDAR depth is coarse and noisy, and their tracked camera poses drift~\cite{newcombe2011kinectfusion,zhou2014slac,dai2017bundlefusion}.
To complete such scans, we estimate the camera poses from on-device data and predict depth from the images and the LiDAR depth~\cite{lin2025promptda}.
We fuse the predicted depth into a TSDF, the same representation as a laser scan.
From this TSDF, \ours completes the coarse voxel structure of the whole scene and generates the detailed shape from the images rather than the noisy depth.

We evaluate \ours on laser scans, mobile RGB-D scans, and feed-forward RGB reconstructions~\cite{da3}.
The scenes come from ScanNet++ and ARKitScenes, and their laser ground truth also covers the regions missing from the input.
On all three input scans, \ours completes the missing regions more accurately than all baselines.
Without images, it completes laser scans more accurately than scan completion methods trained on real scans, although it is trained only on synthetic scenes.
The images help most where they observe what the scanner did not.

In summary, we present the following contributions:
\begin{itemize}
  \item We introduce \ours, which formulates scan completion as observation-conditioned generation by conditioning the pretrained 3D generative model TRELLIS.2 on the scan with its occupied, free, and unknown space and on optional posed images.
  \item We propose a sub-voxel feature aggregation that samples semantic and geometric image features at the eight octants of each voxel and aggregates them with cross-attention, for better pixel alignment with the images.
\end{itemize}

%% file: sec/2_related_jozefdraft_compact.tex
\section{Related Work}
\label{sec:related}
\begin{figure*}[t]
  \centering
  \includegraphics[width=\textwidth]{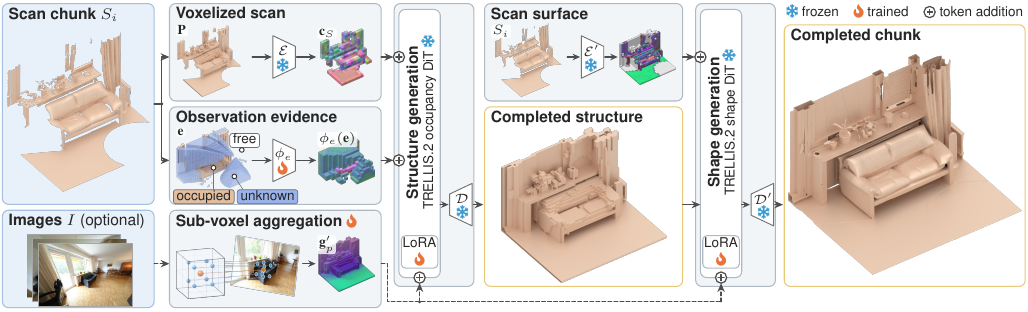}
  \caption{\textbf{Method overview.} We first condition structure generation (stage~1) of TRELLIS.2~\cite{trellis2} on the voxelized scan surface $\mathbf{P}$ and the observation evidence $\mathbf{e}$ of occupied, free, and unknown space, and, for laser scans, shape generation (stage~2) on the scan surface $S_i$ (\cref{sec:method_prior}).
  Besides the scan, optional posed images $I$ condition both stages through learned sub-voxel feature aggregation (\cref{sec:method_images}).
  We then add the scan and image conditions to both stages to generate the completed structure (stage~1) and, on its voxels, the shape latents of the completed chunk (stage~2).
  We keep the TRELLIS.2 transformers frozen and train LoRA adapters (\cref{sec:method_train}).}
  \label{fig:overview}
\end{figure*}

\input{sec/2_related_scancompletion_short}

\paragraph{Generative priors for reconstruction.}
Image and video diffusion models aid sparse-view reconstruction by synthesizing novel views~\cite{wu2024reconfusion,gao2024cat3d,yu2025viewcrafter,liu2024reconx}, or in a closed loop that alternates generative inpainting with geometry-guided optimization~\cite{niG4SplatGeometryGuidedGaussian2025}.
Native 3D generative models learn priors over shapes~\cite{xiang2025trellis,trellis2,zhao2025hunyuan3d} or scenes~\cite{ren2024xcube,wu2024blockfusion,meng2025lt3sd} and are conditioned on one or more views~\cite{chang2025reconviagen,wu2025amodal3r,li2026pixal3d,lin2026mix3r}, on occlusion~\cite{sam3d2025}, or on predicted and measured point maps~\cite{kooInSpaceStructureAware3D2026,yenphraphaiBuildingRomeSingle2026,zadaianchukRecGenReconstructiveGeneration2026}; GenRecon~\cite{genrecon}, T3lescope~\cite{noguchi2026t3lescope}, and WorldSculpt~\cite{niu2026worldsculpt} generate scenes from posed images.
None of them constrains its output to measured surfaces or measured free space; we add the fused scan as an explicit condition and, where it is accurate, as a hard constraint on the generated structure.
Unlike Pixal3D~\cite{li2026pixal3d}, which averages image features at one projection per voxel, we let each voxel attend to features sampled inside it.

%% file: sec/2_related_scancompletion_short.tex
\paragraph{Scan completion.}
Early geometric methods use scanner-derived free space to guide volumetric hole filling~\cite{davis2002holefilling}.
Learned methods complete objects and scenes from partial depth or TSDF~\cite{dai2017epn,song2017sscnet,dai2018scancomplete,dai2020sgnn}, including online fusion~\cite{wu2020scfusion} and self-supervision on real RGB-D scans~\cite{dai2020sgnn,dai2021spsg}.
Known-space handling is established: 3D-EPN~\cite{dai2017epn} preserves occupied and empty voxels in its coarse prediction, and SCFusion~\cite{wu2020scfusion} rejects predictions in observed-empty cells.
Recent methods complete indoor scenes~\cite{meng2025lt3sd,meng2026seen2scene} or partial LiDAR scans~\cite{nunes2024lidiff,zhangOctreeDiffusionSemantic2025,xuPatchScenePatchbasedVoxel2026,chenGenerativeSemanticScene2026,agbasiereCloudDiffusionDiffusionBasedScene2026,yuPlanningOriented3D2026}.
Seen2Scene~\cite{meng2026seen2scene} exploits TSDF visibility in training and conditioning, while Octree Diffusion~\cite{zhangOctreeDiffusionSemantic2025} blends occupied voxels into sampling; neither hard-constrains its output to measured free space.
Concurrent AnchorComplete~\cite{chen2026anchorcomplete} likewise adapts TRELLIS.2~\cite{trellis2} to colored partial point clouds, initializing observed cells with point latents and a binary visibility mask, but uses no image or camera input and no observed-free/unobserved distinction.
Object completion uses captured images~\cite{zhang2021vipc} or generated visual cues~\cite{li2025genpc,wei2025pcdreamer}, without scene-level measured-free-space constraints.
Scene-level image conditioning spans panoramic RGB-D inpainting and candidate selection~\cite{li2024genrc}, iterative VLM-guided Gaussian inpainting~\cite{pingGaussFillerUnleashingVLMExpert2026}, sparse-RGB view generation or repair from estimated geometry~\cite{chenSceneCompleterDense3D2025,shenSparsetoCompleteSparseImage2026}, and LiDAR-gaps repair with surfels~\cite{strobel2026surffill}.
SPAR3S~\cite{lucasSparseAutoregressiveModeling2026} trains on occupied, observed-empty, and unobserved targets, masking unobserved ones from its loss, while Building Rome~\cite{yenphraphaiBuildingRomeSingle2026} uses continuous signed-residual conditioning to separate estimated surfaces, free space, and occlusion; neither hard-constrains its output to a measured scan.
In contrast, we condition on the scan and optional posed images and, for accurate laser scans, directly enforce the measurements: preserve every scan-intersected voxel and remove observed-empty generated cells.
Noisy phone depth remains a soft cue.

%% file: sec/3_method.tex
\section{Method}
\label{sec:method}

Given a partial scan $S$, fused into a truncated signed distance field (TSDF)~\cite{curless1996volumetric}, and, when available, posed images $I$ of the same scene, we generate a single complete scene mesh $\mathcal{M}$.
We cast scan completion as observation-conditioned generation with the pretrained 3D generative model TRELLIS.2~\cite{trellis2} (\cref{fig:overview}).
Besides its surfaces, a scan shows which space it observed to be empty and which it did not observe.
We condition TRELLIS.2 on this observation evidence, so that the completion matches the scanned surfaces and fills in the rest (\cref{sec:method_prior}).
The images often show the unscanned regions, so we condition on them as well (\cref{sec:method_images}).
We train on synthetic rooms with simulated scans (\cref{sec:method_train}) and, following GenRecon~\cite{genrecon}, complete real scenes in overlapping chunks.
We also complete mobile RGB-D scans (\cref{sec:method_loop}).

\paragraph{Generative prior.}
TRELLIS.2~\cite{trellis2} generates a 3D asset from one image in two stages, structure generation and shape generation (\cref{fig:overview}), whose flow transformers turn noise into latents and read the DINOv3~\cite{simeoni2025dinov3} features of the image through cross-attention.
Stage~1 produces a latent on a dense grid of $16^3$ tokens, which a frozen occupancy decoder $\mathcal{D}$ converts into a $64^3$ occupancy grid.
Max-pooled to $32^3$, the occupancy defines the voxels of stage~2, with one token per voxel.
Stage~2 produces a shape latent for each voxel, which a frozen shape decoder $\mathcal{D}'$ converts into a mesh.
We refer to the elements of the $64^3$ grid as cells and to those of the $32^3$ grid as voxels.
TRELLIS.2 has no input for a partial scan and does not use the camera of the image, so we add our conditions to its tokens (\cref{sec:method_train}).

\subsection{Scan Conditioning}
\label{sec:method_prior}
\paragraph{Scan latents.}
We encode the scan with the frozen encoders of TRELLIS.2, so that each stage receives the partial scan in the same latent space as the complete chunks it generates.
In stage~1, we voxelize the scan surface into a surface grid $\mathbf{P}\in\{0,1\}^{64^3}$ and encode it with the frozen occupancy encoder into $\mathbf{c}_S = \mathcal{E}(\mathbf{P}) \in \mathbb{R}^{8\times16^3}$, one latent per token.
In stage~2, the frozen shape encoder $\mathcal{E}'$ encodes the scan surface into scan latents $\mathbf{z}_p$ on the generated voxels $p$.
Voxels without a scan latent receive $\mathbf{z}_p = \mathbf{0}$, and a binary mask $m_p$ marks the voxels that have one.

\paragraph{Observation evidence.}
The surface grid cannot distinguish missing geometry from observed empty space, so stage~1 also takes the observation evidence of the scan TSDF.
TSDF voxels with nonzero fusion weight are observed, as occupied if their signed distance is non-positive and as free otherwise.
All other TSDF voxels are unknown; SG-NN~\cite{dai2020sgnn} and Seen2Scene~\cite{meng2026seen2scene} exclude such voxels from their training losses.
For each cell of the $64^3$ grid, we count its occupied, free, and unknown TSDF voxels and form
\begin{equation}
  \mathbf{e} = \Big[\,\mathbf{1}[n_{\mathrm{occ}}>0],\;
  \tfrac{n_{\mathrm{occ}}}{n},\;
  \tfrac{n_{\mathrm{unk}}}{n},\;
  \tfrac{n_{\mathrm{free}}}{n}\,\Big],
  \label{eq:evidence}
\end{equation}
where $n = n_{\mathrm{occ}} + n_{\mathrm{unk}} + n_{\mathrm{free}}$.
The indicator marks surfaces that occupy a small fraction of a cell, while the fractions describe how much space was observed and what remains unknown.
Because laser scans are accurate, we also use them as a hard constraint on the structure predicted by stage~1.
Before stage~2, we remove the cells that the scan observed to be empty and then add every voxel that the scan surface intersects (\cref{sec:supp_laser_support}).

\subsection{Image Conditioning}
\label{sec:method_images}
Object boundaries often lie inside a token or voxel, so aligning the geometry with the images requires image features from inside its volume.
The cross-attention of TRELLIS.2 reads one image for the whole chunk, for which we use the reference view, the image in which the chunk covers the largest area.
As in GenRecon~\cite{genrecon}, both stages receive DINOv3 features projected at the center of each token or voxel and fused across views with a learned aggregator~\cite{wang2021ibrnet}.
This gives one image feature per token or voxel, although stage~1 predicts occupancy four times finer than its tokens and stage~2 places the surface inside each voxel.

\paragraph{Sub-voxel feature aggregation.}
We let each token or voxel attend to image features sampled at the eight octants of its volume.
Given the image feature $\mathbf{g}_p$ of a token or voxel $p$, we compute
\begin{equation}
  \mathbf{g}'_p = \mathbf{g}_p + \mathrm{Attn}\big(\mathbf{g}_p,\; \{\mathbf{a}_k + \mathbf{r}_k\}_{k \in \mathcal{K}(p)}\big),
  \label{eq:fine}
\end{equation}
where $\mathcal{K}(p)$ contains the eight octant centers, $\mathbf{a}_k$ is the image feature of octant $k$, and $\mathbf{r}_k$ embeds its position in $p$.
Here, $\mathbf{g}_p$ is the query, and $\mathbf{r}_k$ makes $\mathbf{g}'_p$ depend on where in $p$ each feature was sampled.
With the output projection of the attention initialized to zero, $\mathbf{g}'_p$ initially equals $\mathbf{g}_p$.
Stage~1, which determines where geometry exists, aggregates the semantic DINOv3 features of the eight voxels inside each token and then the geometric MoGe-3~\cite{kong2026moge3} features of these voxels with their depth in each view.
Stage~2, which places the surface inside each voxel, aggregates the MoGe-3 features of the eight cells inside each voxel and, for detail below the patch size of the encoder, their RGB-guided upsampling by NAF~\cite{chambon2025naf} (\cref{sec:supp_method_details}).

\subsection{Training}
\label{sec:method_train}
\paragraph{Conditioning injection.}
We add the scan and image conditions to the tokens of both stages.
Before each transformer block $l$, we update each stage-1 token $\mathbf{h}_p$ as
\begin{equation}
  \mathbf{h}_p \leftarrow \mathbf{h}_p + \mathbf{W}^{l}_{S}\,\phi_S(\mathbf{c}_S)_p + \mathbf{W}^{l}_{e}\,\phi_e(\mathbf{e})_p + \mathbf{W}^{l}_{I}\,\mathbf{g}'_p,
  \label{eq:inject}
\end{equation}
where $\phi_S$ is an MLP, $\phi_e$ is a 3D CNN that downsamples $\mathbf{e}$ to the token grid, and all projections $\mathbf{W}^{l}$ are initialized to zero, so that adding the conditions leaves the pretrained model unchanged at the start of training.
Stage~2 adds $\mathbf{W}'^{l}_{S}\,\phi'_S([\mathbf{z}_p, m_p]) + \mathbf{W}'^{l}_{I}\,\mathbf{g}'_p$ to the token of each voxel $p$ in the same way, where $\phi'_S$ is an MLP.
Only stage~1 takes the observation evidence, since it determines where geometry exists.

\paragraph{Data and objective.}
We train on chunks cut from synthetic rooms, each with its complete mesh and rendered views that see it.
To obtain partial scans of these complete chunks, we raycast depth maps from varying sets of cameras onto the chunk mesh and fuse them into a TSDF, treating rays that miss the geometry as observed free space.
Varying the cameras yields scans that range from small fragments to nearly complete chunks.
Each simulated scan provides the surface grid $\mathbf{P}$, the scan latents, and the observation evidence $\mathbf{e}$ in the same form as a real scan.
The frozen TRELLIS.2 encoders map the complete chunk to the targets of both stages, and we train the LoRA adapters~\cite{hu2022lora} and the new modules with the rectified-flow objective~\cite{liu2023flow}.
We randomly drop the image condition during training so that the same model can also complete scans without images.
A dropped condition is set to zero, the null condition of classifier-free guidance~\cite{ho2022classifier} at sampling (\cref{sec:supp_impl}).
\Cref{sec:supp_data} details the data and the simulated scans.

\subsection{Completing Mobile RGB-D Scans}
\label{sec:method_loop}

A mobile RGB-D capture provides $N$ frames, each with an RGB image $I_i$, LiDAR depth $\mathbf{D}_i$, and ARKit intrinsics and a pose with rotation $\mathbf{R}^{\text{ark}}_i$ and camera center $\mathbf{c}^{\text{ark}}_i$.
Unlike a laser scan, its depth is noisy, its poses drift, and its few frames, spread over a room, overlap little.
Besides the capture, we use one fixed calibration of the device camera and no reconstruction, laser scan, or ground truth from the dataset.

\paragraph{Camera estimation and placement.}
As is common for feed-forward reconstruction~\cite{wang2025vggt}, we initialize the cameras with DA3~\cite{da3}, run without poses and scaled to metric with the LiDAR depth, and refine them by bundle adjustment.
The bundle adjustment optimizes the cameras $(\mathbf{R}^{\text{ba}}_i, \mathbf{c}^{\text{ba}}_i)$ jointly with the depths of RoMa v2~\cite{edstedt2025romav2} matches, with robust reprojection and LiDAR depth terms and a prior towards the initial cameras.
We then place the cameras in ARKit's gravity-aligned frame with one rigid transformation $\mathbf{G}$ from $(\mathbf{R}^{\text{ba}}_i, \mathbf{c}^{\text{ba}}_i)$ to $(\mathbf{R}^{\text{ark}}_i, \mathbf{c}^{\text{ark}}_i)$, fitted with RANSAC.
In this frame, we lay out the chunks from the LiDAR points, with their bottom faces on the floor plane of these points.

\paragraph{Depth fusion and conditioning.}
PromptDA~\cite{lin2025promptda} predicts metric depth $\tilde{\mathbf{D}}_i$ from each image $I_i$, prompted by its LiDAR depth $\mathbf{D}_i$.
With these cameras, we filter the depths $\tilde{\mathbf{D}}_i$ and fuse them with space carving into a TSDF~\cite{curless1996volumetric}, the refined RGB-D scan $S$, with the same occupied, free, and unknown states as a laser scan.
Stage~1 receives the surface grid $\mathbf{P}$ and the evidence $\mathbf{e}$ of $S$, but, unlike a laser scan, $S$ does not constrain the predicted structure (\cref{sec:method_prior}).
Stage~2 does not see the RGB-D geometry, whose surfaces are too noisy to be reproduced.
It shapes the surface from the images (\cref{eq:fine}) and completes the rest from its prior.
Each chunk is conditioned on all $N$ frames.
\Cref{sec:supp_rgbd_impl} details the camera estimation and the depth fusion.

%% file: sec/4_experiments.tex
\section{Experiments}
\label{sec:exp}

\providecommand{\tbd}{\todo{--}}

\paragraph{Datasets.}
We train on synthetic rooms from SAGE~\cite{sage10k} and evaluate on real captures from ScanNet++~\cite{yeshwanth2023scannetpp} and ARKitScenes~\cite{baruch2021arkitscenes}.
For laser scans, the input is the first 10\,\% of the laser stations of 26 ScanNet++ scenes outside the training split of Seen2Scene~\cite{meng2026seen2scene}, or the first station of 15 ARKitScenes validation scenes.
All stations form the ground truth, and image-based methods also receive 32 DSLR images or iPad frames.
To measure the effect of the images, we use the 15 ARKitScenes validation scenes in which the input images see the largest fraction of the ground-truth surface that the first station misses.
For mobile RGB-D scans, we use 25 randomly drawn ScanNet++ scenes and the same 15 ARKitScenes scenes, with 32 RGB frames, LiDAR depth, and ARKit poses as input and the laser scans as ground truth.
We also complete DA3~\cite{da3} reconstructions of the 25 ScanNet++ scenes from 16 RGB frames, using predicted depth and cameras only.

\paragraph{Metrics.}

We report the F-score at 2\,cm and CD-L1 in cm over the whole scene (All).
The F-score is also computed in the space that the input scan observed as surface or free space (Scanned) and in the remaining space (Unscanned).
For laser scans, Unscanned is split into the space that the input images see (Seen) and do not see (Unseen).
Depth (cm) and Normal (deg) are input-view median errors over valid rendered pixels, averaged over scenes.
For the image-conditioning ablations, depth edges are pixels in unscanned regions where the rendered depth jumps by more than 5\,\% at the input views.
Edge F1 is the F-score of edge pixels matched within 2 pixels, and Edge CD-L1 the Chamfer distance between back-projected depths near ground-truth edges.
Since the ground truth is incomplete, its unknown regions are excluded from accuracy, as in SG-NN~\cite{dai2020sgnn} and Seen2Scene~\cite{meng2026seen2scene}.

\paragraph{Baselines.}
On laser scans, we compare with surface reconstruction by NKSR~\cite{huang2023nksr} and scan completion by SG-NN~\cite{dai2020sgnn} and Seen2Scene~\cite{meng2026seen2scene}, which we also run with ground-truth object boxes as an oracle.
With images, we compare with the Gaussian splatting of DN-Splatter~\cite{turkulainen2025dnsplatter} supervised by the scan depth, with depth fusion of MapAnything~\cite{keetha2026mapanything} predictions, also completed by SG-NN or Seen2Scene, and with the generative room completion of GenRC~\cite{li2024genrc}.
On mobile RGB-D scans, we compare with the raw fusion of the sensor depth with ARKit poses, our refined RGB-D scan, its screened Poisson reconstruction~\cite{kazhdan2013screened}, and DN-Splatter.
SG-NN, SPSG~\cite{dai2021spsg}, and Seen2Scene complete the refined scan, and GenRC completes the room from the frames.
On DA3 reconstructions, the same completion methods and GenRC start from the DA3 TSDF and depth.
All mobile methods share frames and calibration.
On laser scans, our chunks and the grids of the scan-only baselines span a room extent estimated from more than the partial scan.
We use the released implementations, and \cref{sec:supp_baselines} details their adaptations.

\paragraph{Implementation details.}
\label{sec:impl}
We build on TRELLIS.2~\cite{trellis2}.
Stage~1 uses LoRA rank 8 and AdamW for 85k steps, with learning rates of $3\times10^{-5}$ for LoRA and $10^{-4}$ for the new modules.
Stage~2 is first trained with the image conditions for 100k steps, and its new scan branch is then trained for 20k steps at $10^{-4}$. Both stage drop only the image condition for 20\,\% of the training samples, so that they also complete scans without images.
The training uses an effective batch size of 8.
Each stage samples with 12 Euler steps and classifier-free guidance ($s=7.5$).
The same weights complete laser and reconstructed scans.
Further training and sampling details are in \cref{sec:method_training}.

\begin{table}[t]
\centering
\caption{\textbf{Laser-scan completion.}
Quantitative results on 26 ScanNet++~\cite{yeshwanth2023scannetpp} and 15 ARKitScenes~\cite{baruch2021arkitscenes} laser scans, averaged over all scenes.
Seen and Unseen split the unscanned regions by whether the input images see them; GT boxes are an oracle, and indented rows complete MapAnything fusion.
Our method achieves the highest whole-scene F-score and the lowest CD-L1.}
\label{tab:laser_main}
\begingroup
\small
\setlength{\tabcolsep}{2pt}
\resizebox{\linewidth}{!}{%
\begin{tabular}{@{}lccccccc@{}}
\toprule
 & CD-L1 $\downarrow$ & \multicolumn{4}{c}{F@2cm (\%) $\uparrow$} & \multicolumn{2}{c}{Input-view $\downarrow$} \\
\cmidrule(lr){3-6}\cmidrule(lr){7-8}
 & & & & \multicolumn{2}{c}{Unscanned} & Depth & Normal \\
\cmidrule(lr){5-6}
Method & (cm) & All & Scanned & Seen & Unseen & (cm) & (deg) \\
\midrule
\multicolumn{8}{l}{\textit{Scan only}} \\
NKSR~\cite{huang2023nksr} & 6.53 & 79.8 & 95.8 & 37.7 & 25.9 & \textbf{0.31} & 4.0 \\
SG-NN~\cite{dai2020sgnn} & 5.13 & 77.4 & 93.2 & 38.6 & 23.8 & 1.24 & 4.1 \\
Seen2Scene~\cite{meng2026seen2scene} & 9.68 & 70.3 & 82.0 & 50.4 & 32.6 & 1.44 & 4.5 \\
Seen2Scene + GT boxes & 9.12 & 70.2 & 79.7 & 55.9 & 38.2 & 0.87 & 4.3 \\
Ours (scan only) & \textbf{2.66} & \textbf{85.6} & \textbf{96.7} & \textbf{64.3} & \textbf{49.2} & 0.61 & \textbf{3.0} \\
\midrule
\multicolumn{8}{l}{\textit{Scan + images}} \\
DN-Splatter~\cite{turkulainen2025dnsplatter} & 8.46 & 70.7 & 89.0 & 32.0 & 18.9 & 0.61 & 9.0 \\
MapAnything fusion & 3.01 & 82.9 & \textbf{97.7} & 54.2 & 27.3 & \textbf{0.23} & 4.7 \\
\quad{}+ Seen2Scene & 7.97 & 71.8 & 82.6 & 56.2 & 36.2 & 0.71 & 5.4 \\
\quad{}+ SG-NN & 3.44 & 74.0 & 89.1 & 43.9 & 26.8 & 0.80 & 5.3 \\
GenRC~\cite{li2024genrc} & 10.70 & 60.1 & 76.5 & 18.4 & 15.4 & 3.34 & 9.7 \\
Ours & \textbf{1.82} & \textbf{88.0} & 96.9 & \textbf{75.5} & \textbf{53.3} & 0.39 & \textbf{2.5} \\
\bottomrule
\end{tabular}}
\endgroup
\end{table}

\begin{figure*}[t]
\centering
\includegraphics[width=\textwidth]{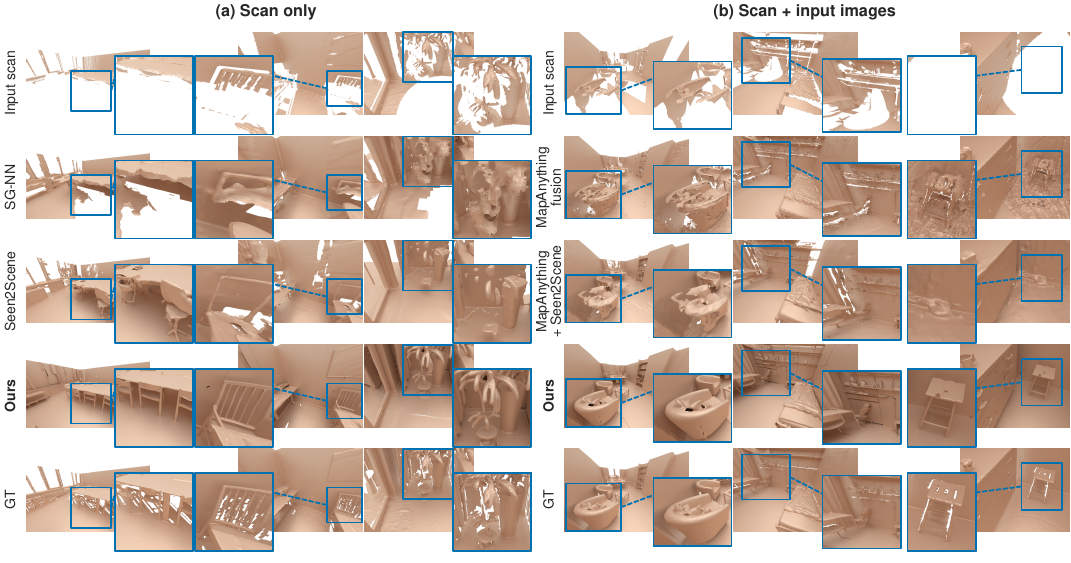}
\caption{\textbf{Completion of laser scans.}
Comparison to scan completion and reconstruction methods (a) from the scan only and (b) from the scan with input images, each on two ScanNet++ scenes and one ARKitScenes scene; zoom-ins show the same region in every row.}
\label{fig:laser_qual}
\end{figure*}

\subsection{Laser Scan Completion}
\label{sec:exp_completion}

We compare with the baselines on laser scans in \cref{tab:laser_main,fig:laser_qual}.
Although trained only on synthetic rooms, our method achieves the highest whole-scene F-score and the lowest CD-L1 with and without images, with the largest margins in the unscanned regions.
Reconstruction methods recover little beyond what is observed.
NKSR fits a surface to the scan, and DN-Splatter, supervised by the scan depth at the input views, reconstructs only what these views see.
MapAnything fusion keeps the scan and adds predicted image depth, so it is the most accurate in the scanned regions but adds little where no image sees.
SG-NN and Seen2Scene re-predict the scan, which costs accuracy in the scanned regions, and GenRC, which completes the room through generated panoramas, deviates most from it.
In \cref{fig:laser_qual}a, SG-NN leaves the floor and the chairs under the table missing, and Seen2Scene generates swivel chairs that ignore the scanned backrest slats, whereas our method completes the chairs around them.
Around the white tub chair in \cref{fig:laser_qual}b, MapAnything fusion leaves fragments that Seen2Scene smooths into a distorted shape.
Since we regenerate the surface instead of copying the scan, the methods that keep the scan have lower input-view depth error.

\begin{figure}[t]
\centering
\includegraphics[width=\linewidth]{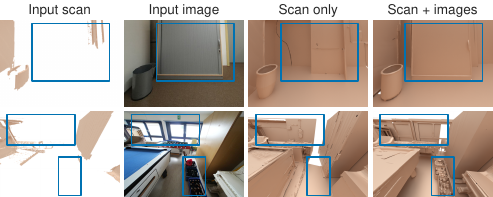}
\caption{\textbf{Scan only \vs scan + images.}
Our laser-scan completion on two ScanNet++ scenes.
With the scan only, the completion in the blue boxes is plausible but does not match the real scene; with the images, it follows what they show: the cabinet in the top row, and the windows and bottle crates in the bottom row.}
\label{fig:scan_images}
\end{figure}

The images raise the F-score most in the unscanned regions that they see, where the completion follows what they show (\cref{fig:scan_images}).
The F-score rises less in the unscanned regions that no image sees and barely changes in the scanned regions.

\subsection{Completion of Reconstructed Scans}
\label{sec:exp_loop}

\begin{figure*}[t]
\centering
\includegraphics[width=\textwidth]{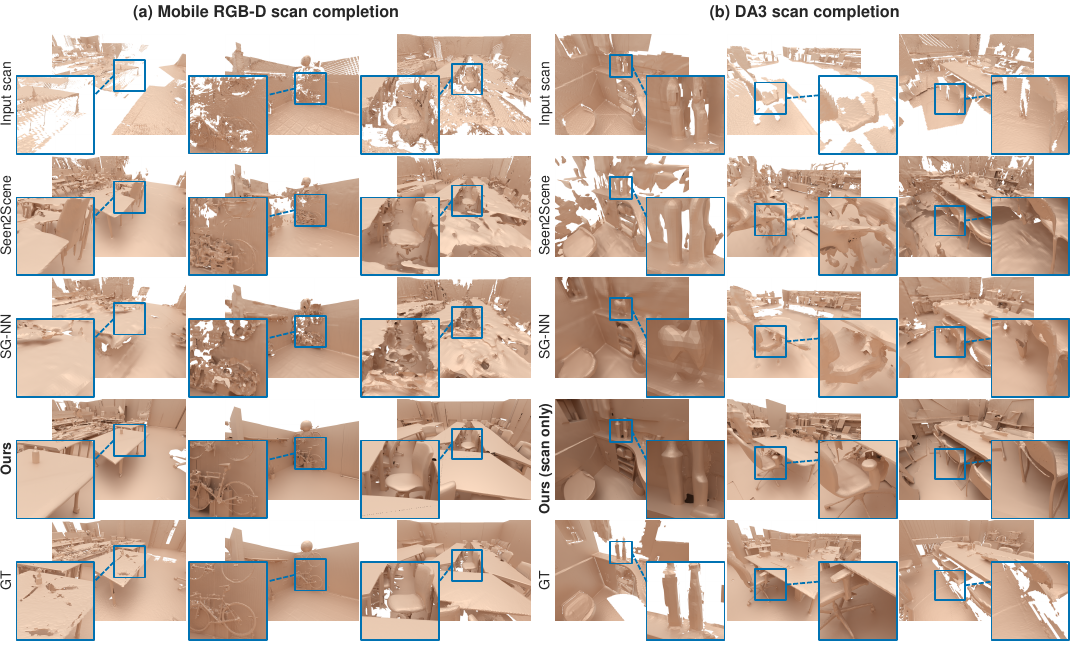}
\caption{\textbf{Completion of reconstructed scans.}
Comparison to scan completion methods on three ScanNet++ scenes each, from (a) a mobile RGB-D scan and (b) a DA3~\cite{da3} reconstruction from 16 RGB frames; zoom-ins show the same region in every row.
In contrast to SG-NN~\cite{dai2020sgnn} and Seen2Scene~\cite{meng2026seen2scene}, our method produces more complete geometry and recovers thin structures such as chair legs.}
\label{fig:rgbd_qual}
\end{figure*}

\begin{table}[t]
\centering
\caption{\textbf{Completion of mobile RGB-D scans.}
Quantitative results on mobile RGB-D scans of 25 ScanNet++ and 15 ARKitScenes scenes, each from 32 RGB-D frames, averaged over all scenes.
Raw fusion uses the ARKit poses and sensor depth; all other methods use our estimated cameras.
Our method achieves the highest whole-scene F-score and the lowest CD-L1.}
\label{tab:rgbd}

\begingroup
\setlength{\tabcolsep}{2pt}
\small
\resizebox{\linewidth}{!}{%
\begin{tabular}{@{}lcccccc@{}}
\toprule
 & CD-L1 $\downarrow$ & \multicolumn{3}{c}{F@2cm (\%) $\uparrow$} & \multicolumn{2}{c}{Input-view $\downarrow$} \\
\cmidrule(lr){3-5}\cmidrule(lr){6-7}
Method & (cm) & All & Scanned & Unscanned & \shortstack{Depth\\(cm)} & \shortstack{Normal\\(deg)} \\
\midrule
Raw RGB-D fusion & 10.08 & 40.3 & 51.3 & 14.1 & 3.28 & 16.6 \\
Refined RGB-D scan & 8.25 & 53.0 & \textbf{68.1} & 14.1 & 2.35 & 10.8 \\
Screened Poisson~\cite{kazhdan2013screened} & 8.41 & 53.0 & 67.6 & 16.0 & 2.38 & 10.0 \\
DN-Splatter~\cite{turkulainen2025dnsplatter} & 8.74 & 52.0 & 67.9 & 12.3 & \textbf{2.31} & 11.9 \\
\midrule
Scan + SG-NN~\cite{dai2020sgnn} & 7.09 & 49.2 & 60.1 & 25.9 & 3.28 & 9.0 \\
Scan + SPSG~\cite{dai2021spsg} & 6.49 & 48.1 & 58.8 & 27.1 & 3.63 & 11.7 \\
Scan + Seen2Scene~\cite{meng2026seen2scene} & 8.45 & 53.4 & 63.9 & 33.9 & 2.53 & 8.1 \\
GenRC~\cite{li2024genrc} & 7.68 & 47.3 & 60.5 & 19.0 & 3.11 & 12.0 \\
\midrule
Ours & \textbf{4.57} & \textbf{56.7} & 64.4 & \textbf{46.2} & 2.67 & \textbf{4.9} \\
\bottomrule
\end{tabular}}
\endgroup
\end{table}

\paragraph{Mobile RGB-D scans.}
We compare with the baselines on mobile RGB-D scans in \cref{tab:rgbd,fig:rgbd_qual}a.
Our method achieves the highest whole-scene F-score and the lowest CD-L1, with the largest gain in the unscanned regions.
Our camera and depth front end lifts the refined RGB-D scan well above raw fusion, but this scan, its screened Poisson mesh, and DN-Splatter reconstruct only what the frames observe.
SG-NN and SPSG re-predict the noisy scanned surfaces at 2\,cm and fall below their input, and Seen2Scene completes more but scores lower in the scanned regions; on the wall-mounted bicycles in \cref{fig:rgbd_qual}a, Seen2Scene and SG-NN produce blobs where our method recovers the wheels and frames.
Because we generate the surface from the images instead of fusing the noisy depth, the refined RGB-D scan stays more accurate in the scanned regions and in input-view depth, while our normal error is much lower.
The supplement contains further comparisons and baselines, failure cases, and runtimes (\cref{sec:supp_results}).

\paragraph{Feed-forward RGB reconstructions.}
We also compare on DA3~\cite{da3} reconstructions (\cref{tab:da3_completion,fig:rgbd_qual}b).
We fuse their depth maps with the filtering of \cref{sec:method_loop} and complete the resulting scans without images.
Our method achieves the highest F-score in every region and the lowest CD-L1 and normal error.
The scan completion methods fill part of the unscanned space but do not improve the scanned regions, and GenRC stays at the level of the DA3 TSDF, which keeps the lowest input-view depth error.

\begin{table}[t]
\centering
\caption{\textbf{Completion of DA3 reconstructions.}
Quantitative results on 25 ScanNet++ scenes, each reconstructed by DA3~\cite{da3} from 16 RGB frames and aligned to the reference cameras by one similarity transform, shared by all methods.
Without images, our method achieves the highest F-score in every region and the lowest CD-L1.}
\label{tab:da3_completion}
\begingroup
\setlength{\tabcolsep}{2pt}
\small
\resizebox{\linewidth}{!}{%
\begin{tabular}{@{}lcccccc@{}}
\toprule
 & CD-L1 $\downarrow$ & \multicolumn{3}{c}{F@2cm (\%) $\uparrow$} & \multicolumn{2}{c}{Input-view $\downarrow$} \\
\cmidrule(lr){3-5}\cmidrule(lr){6-7}
Method & (cm) & All & Scanned & Unscanned & \shortstack{Depth\\(cm)} & \shortstack{Normal\\(deg)} \\
\midrule
DA3 TSDF & 15.08 & 32.2 & 49.5 & 3.8 & \textbf{9.77} & 14.7 \\
\midrule
Scan + SG-NN~\cite{dai2020sgnn} & 12.06 & 34.3 & 47.2 & 17.0 & 10.08 & 12.9 \\
Scan + SPSG~\cite{dai2021spsg} & 10.54 & 35.1 & 47.5 & 19.7 & 10.43 & 14.7 \\
Scan + Seen2Scene~\cite{meng2026seen2scene} & 14.90 & 33.8 & 44.8 & 20.5 & 11.07 & 15.7 \\
GenRC~\cite{li2024genrc} & 10.61 & 31.8 & 44.7 & 14.7 & 11.32 & 15.2 \\
\midrule
Ours (scan only) & \textbf{6.91} & \textbf{42.3} & \textbf{49.8} & \textbf{33.0} & 10.63 & \textbf{11.9} \\
\bottomrule
\end{tabular}}
\endgroup
\end{table}

\subsection{Ablations}
\label{sec:exp_ablation}
\begin{table}[t]
\centering
\caption{\textbf{Laser ablations.}
Ablation study of our scan and image conditioning on the 26 ScanNet++ laser scans, with F-score and Edge F1 in \% and Edge CD-L1 in cm.
Edge metrics are evaluated only for the image-conditioning ablations.}
\label{tab:ablation}
\resizebox{\linewidth}{!}{%
\begin{tabular}{lccccc}
\toprule
 & \multicolumn{3}{c}{F@2cm} & Edge F1 & Edge CD-L1$\downarrow$ \\
\cmidrule(lr){2-4}\cmidrule(lr){5-5}\cmidrule(lr){6-6}
Method & All & Scanned & Unscanned & Unscanned & Unscanned \\
\midrule
w/o sub-voxel aggregation in stage 1 & 88.9 & \textbf{97.0} & 74.9 & 43.8 & 5.6 \\
w/o sub-voxel aggregation in stage 2 & 89.4 & \textbf{97.0} & 76.2 & 43.0 & 5.1 \\
w/o both (GenRecon's image cond.) & 88.5 & 96.9 & 73.6 & 41.4 & 6.0 \\
\midrule
w/o learned scan conditioning & 64.8 & 69.0 & 58.4 & -- & -- \\
w/o observation evidence & 89.2 & 96.7 & 75.8 & -- & -- \\
\midrule
Full & \textbf{89.8} & \textbf{97.0} & \textbf{77.4} & \textbf{44.9} & \textbf{4.7} \\
\bottomrule
\end{tabular}}
\end{table}
\begin{table}[t]
\centering
\caption{\textbf{Mobile RGB-D ablations.}
Ablation study of our mobile RGB-D pipeline on 8 scenes, with F-scores in \% and input-view depth errors in cm.}
\label{tab:rgbd_ablation}
\begingroup
\setlength{\tabcolsep}{8pt}
\resizebox{\linewidth}{!}{%
\begin{tabular}{lcccccc}
\toprule
 & F@1cm $\uparrow$ & \multicolumn{3}{c}{F@2cm $\uparrow$} & F@5cm $\uparrow$ & Depth $\downarrow$ \\
\cmidrule(lr){3-5}
Method & All & All & Scanned & Unscanned & All & (cm) \\
\midrule
w/o bundle adjustment & 19.9 & 48.7 & 51.6 & 45.0 & 80.9 & 3.14 \\
w/o placement & 23.2 & 50.1 & 53.6 & 44.0 & 81.0 & 3.85 \\
raw LiDAR instead of PromptDA & 28.7 & 59.0 & 66.7 & 47.0 & 86.3 & 2.00 \\
Scan + images in both stages & 27.9 & 55.9 & 63.6 & 40.5 & 85.1 & 2.03 \\
Scan-only completion & 29.1 & 58.6 & 66.7 & 40.3 & 88.0 & \textbf{1.97} \\
\midrule
Ours (final) & \textbf{31.0} & \textbf{60.6} & \textbf{68.4} & \textbf{48.3} & \textbf{88.1} & 2.03 \\
\bottomrule
\end{tabular}}
\endgroup
\end{table}

\begin{figure}[t]
\centering
\includegraphics[width=\linewidth]{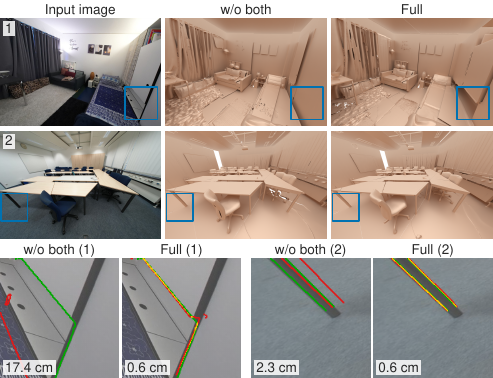}
\caption{\textbf{Pixel alignment.}
Our full model (Full) and the same model without sub-voxel feature aggregation in both stages (w/o both, \cref{tab:ablation}), rendered at the input cameras; zoom-ins (blue boxes) show unscanned regions with large Edge F1 gains of Full.
Depth edges of the completion are red, of the ground truth green, and of both yellow; numbers are median red-to-green distances.
The aggregation places the edges closer to the ground truth.}
\label{fig:imgcond_ablation}
\end{figure}

\paragraph{Scan conditioning.}
We ablate the learned scan conditions by disabling them in both stages of Full at inference, keeping the image conditions and the hard constraint (\cref{tab:ablation}).
The F-score drops in both scanned and unscanned regions: the hard constraint, which adds the scanned voxels and removes observed free space after generation, cannot replace the scan as a condition.
We also ablate the observation evidence of \cref{eq:evidence} by conditioning stage~1 on the scan latent alone.
The F-score drops most in the unscanned regions, as the scan latent alone does not distinguish observed free space from unobserved space.

\paragraph{Image conditioning.}
We ablate sub-voxel feature aggregation in stage~1, in stage~2, and in both (\cref{tab:ablation}).
Each ablation lowers the F-score mainly in the unscanned regions; removing it from stage~1 costs more F-score and Edge CD-L1, and removing it from stage~2 more Edge F1.
In stage~1, the aggregation gives each token image features below its own resolution, which places the completed structure, and in stage~2 it adds sub-voxel detail, which sharpens edges.
Without both, the edges of the completion are missing or offset from the image boundaries (\cref{fig:imgcond_ablation}).

\paragraph{Mobile RGB-D pipeline.}
Removing bundle adjustment or the placement of \cref{sec:method_loop} lowers the F-score most (\cref{tab:rgbd_ablation}), and fusing the raw LiDAR depth instead of the PromptDA depth lowers it at every threshold, most at 1\,cm.
Conditioning both stages on the scan and the images, with the structure constrained to the scan as for laser scans (\cref{sec:method_prior}), lowers the F-score in both the scanned and the unscanned regions, as the fused mobile scan is too noisy to serve as condition and constraint.
Scan-only completion lowers it most in the unscanned regions (40.3 vs.\ 48.3), where the images show what the scan misses, although its depth error is slightly lower (1.97 vs.\ 2.03\,cm).
Since both settings are worse than ours, only the images condition stage~2 for mobile RGB-D scans, and the scan does not constrain the structure (\cref{sec:method_loop}).

\subsection{Limitations}
\label{sec:limitations}
Our RGB-D pipeline relies on the ARKit poses to place the reconstruction: a capture with corrupted ARKit poses cannot be processed, and on one test scene with inconsistent poses, every deployable method fails.
Since the surface is generated from the images, it is slightly less accurate in depth than the fused depth where the capture observed it.
In unscanned regions that no input image sees, the completion comes from the prior and can differ from the real scene.

%% file: sec/5_conclusion.tex
\section{Conclusion}
\label{sec:conclusion}
We presented \ours, which completes real-world indoor scans by casting scan completion as observation-conditioned generation with a pretrained 3D generative model.
We condition this model on the scan with its occupied, free, and unknown space and, optionally, on posed images.
Our sub-voxel feature aggregation improves the pixel alignment with these images.
Although trained only on synthetic scenes, \ours completes laser scans, mobile RGB-D scans, and feed-forward reconstructions more accurately than all baselines over whole scenes, most clearly in the unscanned regions.
We see this work as a step toward complete digital twins that match the real scenes.

%% file: sec/X_suppl.tex
\clearpage
\setcounter{page}{1}
\maketitlesupplementary
\appendix

This supplement describes the generation of our training data (\cref{sec:supp_data}), training and inference (\cref{sec:supp_impl}), further details of the method (\cref{sec:supp_method_details}) and of the RGB-D pipeline (\cref{sec:supp_rgbd_impl}), the evaluation protocol and the baselines (\cref{sec:supp_baselines}), and additional results (\cref{sec:supp_results}).
Citations refer to the reference list of the main paper.

\input{sec/supp_method}

\input{sec/supp_protocol}

\section{Additional Results}
\label{sec:supp_results}
\input{sec/supp_qualitative}

\input{sec/supp_tables}

%% file: sec/supp_method.tex
\section{Training Data and Simulated Scans}
\label{sec:supp_data}
We train on chunks cut from the synthetic rooms of SAGE~\cite{sage10k}, about 14k chunks, with 16 to 160 rendered views per room (median 40).
For each chunk, the images condition the model through 1 to 16 views in which the chunk is visible.

\paragraph{Fusion scans.}
We select cameras whose frustum contains the chunk center: the 1 or 3 cameras closest to a random seed camera, or 4 or 12 evenly spaced cameras.
We raycast $512^2$ depth maps on the ground-truth chunk mesh, treat rays that miss the geometry as observed free space, discard hits at grazing angles above $78^\circ$, and fuse the depth maps into a $256^3$ TSDF with a truncation of 5 voxels.
The TSDF gives the per-cell counts of \cref{eq:evidence}.
We keep a scan only if it covers between 2\% and 98\% of the occupied cells.

\paragraph{Scan inputs.}
For the scan latents, we raycast the same views at $2048^2$, fuse them into the same TSDF, and extract a mesh with marching cubes and 10 iterations of Taubin smoothing.
Stage~1 voxelizes this mesh at $64^3$ in the same way as its training targets to obtain $\mathbf{P}$, and stage~2 encodes it with the frozen shape encoder.
Both stages are trained on these fusion scans only; each sample draws one of the scans of its chunk at random.

\section{Training and Inference}
\label{sec:supp_impl}
\label{sec:method_training}

\paragraph{Training and sampling.}
We train with the rectified-flow objective~\cite{liu2023flow} and LoRA adapters~\cite{hu2022lora} on the TRELLIS.2 weights.
Stage~1 starts from TRELLIS.2 and trains LoRA rank 8 ($\alpha=16$), the image-conditioning modules, and the scan and evidence branches, randomly dropping the scan, the images, or both.
The final stage~2 starts from a stage-2 model trained with the image conditions alone for 100k steps, freezes all its parameters, including LoRA and image conditioning, and trains only the new scan branch.
AdamW uses learning rates of $3\times10^{-5}$ for LoRA and $10^{-4}$ for new modules, with 1k warmup steps and cosine decay to one tenth from 66k to 85k steps in stage~1 and from 10k to 20k steps in stage~2; both use effective batch size 8 and EMA 0.9995.
In 20\,\% of the samples, both stages drop only the image condition (\cref{sec:impl}); in another 10\,\%, they drop only the scan, and in 10\,\% in stage~1 or 5\,\% in the final stage~2, they drop all conditions.
Full in \cref{tab:ablation} shares stage~1 with the final model, but its stage~2 is trained from TRELLIS.2 with the scan and image conditions together for 50k steps.
The other rows of \cref{tab:ablation} retrain the stages they change, except w/o learned scan conditioning, which disables the scan conditions of Full at inference.
We use classifier-free guidance~\cite{ho2022classifier} in both stages, with one scale $s$ for images and scan together,
\begin{equation}
  \hat{\mathbf{v}} = \mathbf{v}_\theta(\varnothing,\varnothing) + s\big[\mathbf{v}_\theta(I,S) - \mathbf{v}_\theta(\varnothing,\varnothing)\big],
  \label{eq:cfg}
\end{equation}
where $\mathbf{v}_\theta(I,S)$ is the predicted velocity given images $I$ and scan $S$ and $\varnothing$ marks a dropped condition; from the scan alone, the conditional term is $\mathbf{v}_\theta(\varnothing,S)$.
Both stages sample with 12 Euler steps and $s=7.5$ for $t\in[0.6,1]$ ($t=1$ is pure noise), with guidance rescale 0.7 and time rescale 5 in stage~1 and 0.5 and 3.0 in stage~2.

\paragraph{Scene-level inference.}
TRELLIS.2 generates a single object inside a fixed cube; a whole room in one cube would leave its $64^3$ grid too coarse.
We therefore tile the scene into overlapping cubes with an edge of $1.11\times$ the scene height, so that every chunk spans the room from floor to ceiling, with the bottom face on the floor, where the generator expects it from training.
After completion, the chunks are merged by keeping every face from the chunk whose center is closest in the ground plane~\cite{genrecon}.
For the DA3 reconstructions of \cref{tab:da3_completion}, both stages instead denoise the overlapping chunks jointly and average their latents where they overlap after every step~\cite{bartal2023multidiffusion}, before the same merge.
With images, each chunk is conditioned on up to 16 images on laser scans, those in which it covers the largest area, and on all 32 frames on mobile RGB-D scans; the cross-attention of TRELLIS.2 reads the image in which the chunk covers the largest area.

\paragraph{Room extent on laser scans.}
On ScanNet++, our chunks tile the horizontal scene extent of GenRecon~\cite{genrecon}, with the height from the input scan, and all methods are scored inside the horizontal bounding box of the points that define this extent, enlarged by 10\,cm.
On ARKitScenes, all methods are scored inside the horizontal box of the room crop of SceneFun3D (Delitzas et al., CVPR 2024), enlarged by 10\,cm.
Accuracy is measured against the full all-station mesh, so that correct surfaces at the border of the region are not counted as errors.

\section{Method Details}
\label{sec:supp_method_details}

\paragraph{Hard constraint on laser scans.}
\label{sec:supp_laser_support}
\label{sec:method_completion}
Stage~2 generates the shape only on the voxels it is given, its \emph{support}, which is the structure predicted by stage~1.
Since a laser scan is accurate to millimeters, we also use it as a hard constraint on the support.
We remove the predicted structure from cells that the scan observed to be empty and then add every voxel of the $32^3$ grid that the scan surface intersects, so that stage~2 can reproduce every measured surface even where stage~1 missed it.
For laser scans, the stage~2 support is
\begin{equation}
  \mathbf{V} = \operatorname{pool}\big(\mathbf{O} \land \lnot\mathbf{F}\big) \;\lor\; \mathbf{P}_{32},
  \label{eq:support}
\end{equation}
where $\mathbf{O}$ is the stage-1 occupancy on the $64^3$ grid, decoded from the generated latent and thresholded at a logit of 0, $\operatorname{pool}$ is $2\times$ max-pooling to the $32^3$ grid, and $\mathbf{P}_{32}$ marks the $32^3$ voxels that the scan surface intersects.
$\mathbf{F}$ marks the $64^3$ cells that the scan observed to be empty: the TSDF exceeds 2\,cm at all eight octant centers of the cell, and neither the cell nor any of its 26 neighbors contains the scan surface.
For mobile RGB-D scans, the support is the pooled stage-1 occupancy alone.

\paragraph{Sub-voxel feature aggregation in stage~1.}
Stage~1 predicts its $64^3$ occupancy from $16^3$ tokens, so a token that reads the images only at its center cannot place the surfaces it sees within its volume.
Let $\mathbf{g}_p$ be the image feature of a token $p$.
We project its eight octants $k \in \mathcal{K}(p)$, the voxels inside $p$, into every view $v$, gather their DINOv3 features $\mathbf{d}_{k,v}$, and let the token attend to them,
\begin{equation}
  \mathbf{g}'_p = \mathbf{g}_p + \mathrm{Attn}\big(\mathbf{g}_p,\; \{\mathcal{A}(\{\mathbf{d}_{k,v}\}_v) + \mathbf{r}_k\}_{k \in \mathcal{K}(p)}\big),
  \label{eq:adaptive_dino}
\end{equation}
where $\mathcal{A}$ is the view aggregator, $\mathbf{r}_k$ a learned embedding of the octant, and $\mathrm{Attn}$ a cross-attention with rotary encodings~\cite{su2024roformer} of the token and octant positions; this is \cref{eq:fine} with $\mathbf{a}_k = \mathcal{A}(\{\mathbf{d}_{k,v}\}_v)$.
After \cref{eq:adaptive_dino}, the token attends to the MoGe-3~\cite{kong2026moge3} encoder features $\mathbf{f}_{k,v}$ and the depths $z_{k,v}$ of all octant--view pairs,
\begin{equation}
  \mathbf{g}'_p \leftarrow \mathbf{g}'_p + \mathrm{Attn}\big(\mathbf{g}'_p,\; \{\mathrm{MLP}([\mathbf{f}_{k,v}, \gamma(z_{k,v}), \mathbf{r}_k])\}_{k \in \mathcal{K}(p),\, v}\big),
\end{equation}
where $\gamma$ concatenates the normalized depth $\tilde z = z / 9\,\mathrm{m}$ with $\sin(2^{j+1}\pi\tilde z)$ and $\cos(2^{j+1}\pi\tilde z)$ for $j = 0,\dots,8$, with the same rotary encodings.
The output projections of both attentions start at zero, so that $\mathbf{g}'_p$ initially equals $\mathbf{g}_p$.
Both cross-attentions have 512 channels and 8 heads.

\paragraph{Sub-voxel feature aggregation in stage~2.}
Stage~2 places the surface inside each occupied voxel, which needs geometric detail below the voxel size where the scan is missing or unreliable.
For a voxel $p$ with center $\mathbf{x}_p$, side length $\Delta$, and image feature $\mathbf{g}_p$, we read at its eight octant centers $\mathbf{x}_k = \mathbf{x}_p + \boldsymbol{\delta}_k$, $k \in \mathcal{K}(p)$, with $\boldsymbol{\delta}_k \in \{\pm \Delta/4\}^3$, fuse the views per octant into $\mathbf{a}_k$, and let the voxel attend to them,
\begin{equation}
  \mathbf{g}'_p = \mathbf{g}_p + \mathrm{Attn}\big(\mathbf{g}_p,\; \{\mathbf{a}_k + \mathbf{r}_k\}_{k \in \mathcal{K}(p)}\big),
  \label{eq:shape_attn}
\end{equation}
where $\mathbf{r}_k$ embeds the offset $\boldsymbol{\delta}_k$; this is \cref{eq:fine}, and the output projection again starts at zero.
In view $v$, the MoGe-3 encoder feature map $\mathbf{M}_v$ is a sum of four of its intermediate layers, and NAF~\cite{chambon2025naf} upsamples it to the resolution of the image $I_v$ under its guidance, $\mathbf{M}^{\uparrow}_v = \mathrm{NAF}(\mathbf{M}_v, I_v)$.
We read both maps at the projection $\pi_v(\mathbf{x}_k)$ of each octant center into view $v$, $\mathbf{f}_{k,v} = \mathbf{M}_v(\pi_v(\mathbf{x}_k))$ and $\mathbf{f}^{\uparrow}_{k,v} = \mathbf{M}^{\uparrow}_v(\pi_v(\mathbf{x}_k))$, and fuse the views per octant,
\begin{equation}
  \mathbf{a}_k = \mathcal{A}\big(\{\mathrm{MLP}([\mathbf{f}_{k,v}, \mathbf{f}^{\uparrow}_{k,v}])\}_v\big),
  \label{eq:shape_features}
\end{equation}
where $\mathcal{A}$ is the view aggregator, before the voxel attends to its octants in \cref{eq:shape_attn}.
The attention has 256 channels and 4 heads, the MoGe-3 features have 1024 channels, and NAF upsamples them to the $512^2$ resolution of the input image.

\paragraph{Scan and evidence branches.}
A per-token MLP $\phi_S$ maps the scan latent $\mathbf{c}_S$, and a small 3D CNN $\phi_e$ maps the evidence $\mathbf{e}$ of \cref{eq:evidence}, onto the $16^3$ token grid, both with 256 channels; in both stages the scan features are added to the tokens before every transformer block, like the image features.

\section{Mobile RGB-D Pipeline}
\label{sec:supp_rgbd_impl}

\paragraph{Bundle adjustment.}
\label{sec:supp_rgbd_cameras}
The DA3~\cite{da3} cameras of \cref{sec:method_loop}, moved onto the ARKit cameras by one rigid fit, are the initial cameras $\{\hat{\mathbf{R}}_i, \hat{\mathbf{c}}_i\}_{i=1}^N$.
RoMa v2~\cite{edstedt2025romav2} matches every pair of frames and predicts the precision of each match, and each match has a single unknown, its depth $z_m$ in the first view.
The bundle adjustment minimizes
\begin{equation}
  E\big(\{\mathbf{R}_i, \mathbf{c}_i\}_{i=2}^N, \{z_m\}\big) = \mathcal{L}_{\text{match}} + \mathcal{L}_{\text{depth}} + \mathcal{L}_{\text{pose}},
  \label{eq:ba}
\end{equation}
with the first camera fixed; we optimize it with Levenberg--Marquardt, eliminating the depths with the Schur complement~\cite{triggs1999bundle}.
The match term $\mathcal{L}_{\text{match}} = \sum_m \rho_{\text{GM}}(\|\mathbf{r}_m\|^2)$ applies the Geman--McClure kernel~\cite{geman1987gm}, annealed by graduated non-convexity~\cite{yang2020gnc}, to the residual $\mathbf{r}_m$ of each match, defined below; $\mathcal{L}_{\text{depth}}$ ties each depth to the LiDAR depth of the first view with a Cauchy kernel; and $\mathcal{L}_{\text{pose}}$ keeps every camera close to its initial estimate, which stabilizes cameras with few or ambiguous matches, \eg on textureless walls.
For a pair of frames $(a, b)$, RoMa v2 gives matches $(\mathbf{u}_m, \mathbf{u}'_m)$ with a predicted precision $\boldsymbol{\Lambda}_m \in \mathbb{R}^{2\times2}$ of the location $\mathbf{u}'_m$ in view $b$; we discard matches whose forward--backward cycle error exceeds 4\,px.
The depth $z_m$ along the ray of $\mathbf{u}_m$ in view $a$ places the point
\begin{equation}
  \mathbf{y}_m = \mathbf{R}_b\mathbf{R}_a^{\top}\big(z_m\mathbf{K}^{-1}\tilde{\mathbf{u}}_m - \mathbf{t}_a\big) + \mathbf{t}_b
\end{equation}
in the camera frame of view $b$, with homogeneous pixel coordinates $\tilde{\mathbf{u}}_m$, and its residual is
\begin{equation}
  \mathbf{r}_m = \Big[\boldsymbol{\Lambda}_m^{1/2}\big(\pi(\mathbf{y}_m) - \mathbf{u}'_m\big),\;\; \tfrac{1}{\sigma_d}\big(\log y_{m,z} - \log \mathbf{D}_b(\mathbf{u}'_m)\big)\Big].
\end{equation}
The depth entry is dropped where view $b$ has no valid LiDAR depth, and matches without LiDAR depth at $\mathbf{u}_m$ are discarded.
The depth and pose terms of \cref{eq:ba} are
\begin{equation}
\begin{gathered}
  \mathcal{L}_{\text{depth}} = \sum_m \rho_{\text{C}}\Big(\tfrac{1}{\sigma_d}\big(\log z_m - \log \mathbf{D}_a(\mathbf{u}_m)\big)\Big), \\
  \mathcal{L}_{\text{pose}} = \sum_i \tfrac{1}{\sigma_R^2}\big\|\log(\mathbf{R}_i\hat{\mathbf{R}}_i^{\top})^{\vee}\big\|^2 + \tfrac{1}{\sigma_c^2}\|\mathbf{c}_i - \hat{\mathbf{c}}_i\|^2,
\end{gathered}
\end{equation}
with the camera centers $\mathbf{c}_i = -\mathbf{R}_i^{\top}\mathbf{t}_i$.

For the bundle adjustment of \cref{eq:ba}, we sample 10k RoMa v2 matches for every pair of frames at $1920\times1440$, keep matches with a cycle error below 4\,px, and clip the standard deviation implied by RoMa's precision to $[0.5, 20]$\,px.
LiDAR depths are used between 0.2 and 5\,m and away from depth edges, with $\sigma_d = 0.02$ in log-depth; the pose prior has standard deviations of $0.1^\circ$ and 0.5\,cm.
The Geman--McClure scale is annealed from $1000$ to $9$ (in units of the whitened residual) by a factor of 1.4 per stage, with 10 Levenberg--Marquardt iterations per stage and 60 in the last one.
\Cref{tab:supp_ba_cameras} in \cref{sec:supp_results} compares this bundle adjustment with structure from motion.

\paragraph{Placement of the reconstruction.}
The placement of \cref{sec:method_loop} is one rigid transformation $\mathbf{G}$ from the bundle-adjusted poses $(\mathbf{R}^{\text{ba}}_i, \mathbf{c}^{\text{ba}}_i)$ to the ARKit poses $(\mathbf{R}^{\text{ark}}_i, \mathbf{c}^{\text{ark}}_i)$, in their metric, gravity-aligned frame; a rotation fitted to the ARKit orientations would take on their heading drift, and one fitted to the camera centers would turn their height drift into a tilt, so we take the tilt from the orientations and the heading and translation from the centers,
\begin{equation}
  \mathbf{G} = \begin{bmatrix} \mathbf{R}_z(\psi)\,\mathbf{R}_0 & \bar{\mathbf{c}}^{\text{ark}} - \mathbf{R}_z(\psi)\,\mathbf{R}_0\,\bar{\mathbf{c}}^{\text{ba}} \\ \mathbf{0}^{\top} & 1 \end{bmatrix},
  \label{eq:placement}
\end{equation}
where $\mathbf{R}_0$ is the smallest rotation that turns the up direction $\bar{\mathbf{R}}^{\top}\mathbf{e}_z$, with $\bar{\mathbf{R}}$ the chordal mean of $\mathbf{R}^{\text{ark}}_i(\mathbf{R}^{\text{ba}}_i)^{\top}$, into the vertical $\mathbf{e}_z$, the heading $\psi$ about the vertical solves a two-dimensional Procrustes problem on the horizontal camera centers, and $\bar{\mathbf{c}}$ are mean centers.
All means are taken over an inlier set $\mathcal{I}$ from RANSAC: each hypothesis is fitted to three random cameras, and its inliers lie within $\tau_c$ of their ARKit centers and within $\tau_R$ of their ARKit orientations.
The heading $\psi$ minimizes
\begin{equation}
  \sum_{i \in \mathcal{I}} \big\| \Pi_{xy}\big(\mathbf{R}_z(\psi)\mathbf{R}_0(\mathbf{c}^{\text{ba}}_i - \bar{\mathbf{c}}^{\text{ba}}) - (\mathbf{c}^{\text{ark}}_i - \bar{\mathbf{c}}^{\text{ark}})\big) \big\|^2,
\end{equation}
where $\Pi_{xy}$ keeps the horizontal components; the minimizer has a closed form.

The RANSAC placement of \cref{eq:placement} draws 500 hypotheses from three random cameras each and uses $\tau_c = 30$\,cm and $\tau_R = 10^\circ$.
The chunks are laid out from the LiDAR points of the input frames, and their bottom faces lie exactly on the floor plane, the most populated 5\,mm height bin of these points.

\paragraph{Depth and fusion.}
The metric scale of DA3 is the median over frames of the per-frame median ratio between LiDAR and predicted depth, using LiDAR depths between 0.2 and 3\,m.
PromptDA runs on the distorted RGB images at $1008\times756$ with the raw $256\times192$ LiDAR depth as prompt; its depth is resized to $504\times378$ and undistorted with the fixed calibration.
Before fusion, we keep depths between 0.1 and 6\,m, drop a band of $5\times5$ pixels around depth edges with a relative jump above 5\%, drop pixels whose surface is seen at more than $75^\circ$ from its normal, and drop points that lie more than 3\,cm in front of the depth seen by at least two other frames.
The TSDF uses 1.1\,cm voxels, a truncation of 3.3\,cm, and space carving.

%% file: sec/supp_protocol.tex
\section{Evaluation Protocol and Baselines}
\label{sec:supp_baselines}
\paragraph{Evaluation protocol.}
On laser scans, we sample 3M points uniformly on each mesh and measure point-to-mesh distances.
Precision and recall at a threshold are the shares of predicted and of ground-truth points within this distance of the other mesh, the F-score is their harmonic mean, and CD-L1 is half the sum of the mean distances in both directions.
Predicted points in space that the ground-truth scan never observed count neither in precision nor in CD-L1, and each region scores recall with its ground-truth points and precision with its predicted points.
A point is Seen if it projects into an input image and no ground-truth surface lies more than 2\,cm in front of it; points at the image border or within 10\,cm of a camera count as neither Seen nor Unseen.
Image-based methods receive 32 DSLR images evenly spaced in capture order on ScanNet++ and 32 frames evenly spaced in time from one iPad video on ARKitScenes.
Depth and Normal are medians over the input views of the absolute depth error and of the angle between face normals, at valid pixels where both the mesh and the ground truth have a surface, and all means are over scenes, each with equal weight.

\paragraph{Mobile RGB-D scans and DA3 reconstructions.}
We sample 20k points per m$^2$ on each mesh, at least 10k and at most 3M, and score every method inside our chunks with their bottom faces lowered by 5\,cm; Scanned and Unscanned follow the space that the refined RGB-D scan observes, for every method.
DA3 reconstructs the scene from 16 of the 32 frames; for scoring only, one similarity transformation per scene, fitted from its camera centers to the official cameras, the reference cameras of \cref{tab:da3_completion}, maps every method into the laser frame, and a ground-truth region without any prediction scores an F-score of zero.

\paragraph{Baselines.}
Every baseline receives the inputs of its setting and runs with its released code and models; below, we describe each method and what we changed or chose.
On mobile RGB-D scans, where a baseline has several official or natural variants, such as its depth source or meshing, we report the one with the highest mean F-score at 2\,cm.

\paragraph{NKSR and screened Poisson reconstruction.}
NKSR~\cite{huang2023nksr} fits a surface to the points and normals of the laser scan with its default detail level, and screened Poisson reconstruction~\cite{kazhdan2013screened} meshes the points of the refined RGB-D scan with a 5\,\% density trim.

\paragraph{SG-NN and SPSG.}
SG-NN~\cite{dai2020sgnn} and SPSG~\cite{dai2021spsg} complete a scan at 2\,cm with their released models, trained on Matterport3D.
On mobile RGB-D scans, both complete the refined scan on the same grid, which covers it extended by 16\,cm up to its 99.9th height percentile, and SPSG runs in overlapping chunks over the full room height.

\paragraph{Seen2Scene.}
Seen2Scene~\cite{meng2026seen2scene} (S2S) completes partial scans with a flow model trained on real ScanNet++ scans.
We run the released model without object boxes and, on laser scans, also with ground-truth object boxes, which are annotated on the full scan and thus an oracle (on ARKitScenes, the official 3D object-detection boxes).
The released model completes a scene inside a box 256 voxels, or 2.8\,m, tall; on the ScanNet++ laser scans, on average 18\,\% of the ground-truth surface lies above this box, so the CD-L1 of Seen2Scene there is 12.2\,cm overall but 4.3\,cm below this height.
On mobile RGB-D scans, it completes the refined scan and, on ScanNet++, DN-Splatter, whose F-score in the scanned regions is the highest there (\cref{tab:supp_rgbd_snpp}); it was trained on 21 of the 25 ScanNet++ test scenes, which favors it.

\paragraph{Scan depth for the laser image baselines.}
MapAnything and GenRC receive, as depth input, the input scan rendered into the 32 input views and filtered with the RANSAC affine fit of DA3 and back-face removal.

\paragraph{DN-Splatter and AGS-Mesh.}
DN-Splatter~\cite{turkulainen2025dnsplatter} and AGS-Mesh~\cite{ren2025agsmesh} optimize Gaussian splats with depth and normal priors and extract a mesh.
On laser scans, DN-Splatter uses the 32 images and cameras of the other image-based baselines, the depth of the input scan rendered at these views, and the training and meshing settings of the mobile experiments.
We report its mesh culled to the faces seen by at least one input view.

\paragraph{MapAnything.}
On laser scans, MapAnything~\cite{keetha2026mapanything} receives the images, this depth, the intrinsics, and the camera poses and processes all views jointly; we scale its predicted depth by the median over views of the per-view median ratio of scan to predicted depth, using scan depths of 0.2--3\,m, and fuse it with the input cameras into a TSDF with 1.1\,cm voxels, a 3.3\,cm truncation, and space carving.
The TSDF keeps the input scan and adds image depth only at voxels the scan left inactive.
Seen2Scene, without object boxes, and SG-NN complete this TSDF with the same settings and boxes as on the scan alone, and both are scored on their raw output with the Scanned / Unscanned split of the input scan.

\paragraph{GenRC.}
GenRC~\cite{li2024genrc} completes a room from RGB-D images with panoramas generated by a 2D diffusion model.
We sample its completion cameras inside the box of its initial mesh rather than of its growing mesh, which otherwise extends far beyond the room, and build that mesh from the input depth only, without its learned depth inpainting (\texttt{--use\_only\_gt\_depth}).
Its inputs are resized to the required $640\times480$, and on laser scans the main table reports its raw output.

\paragraph{Depth fusion on mobile RGB-D scans.}
Raw RGB-D fusion fuses the sensor depth of the 32 frames with their ARKit poses, without pose optimization or learned depth, using the depth range, edge mask, free-space check, and TSDF of our pipeline but no space carving.
The refined RGB-D scan is the output of our shared front end of bundle adjustment and PromptDA and the input of our method.
Two variants replace PromptDA by MapAnything, from the RGB frames, the raw LiDAR depth, and our cameras, scaled to the LiDAR depth, or by DA3~\cite{da3}, posed with our cameras.

\paragraph{GenRecon and Ours (images only).}
GenRecon~\cite{genrecon} is the released GenRecon model on the same images, without the scan; on mobile RGB-D scans, Ours (images only) is our model with the scan conditions dropped.

%% file: sec/supp_qualitative.tex
\begin{figure*}[p]
\centering
\includegraphics{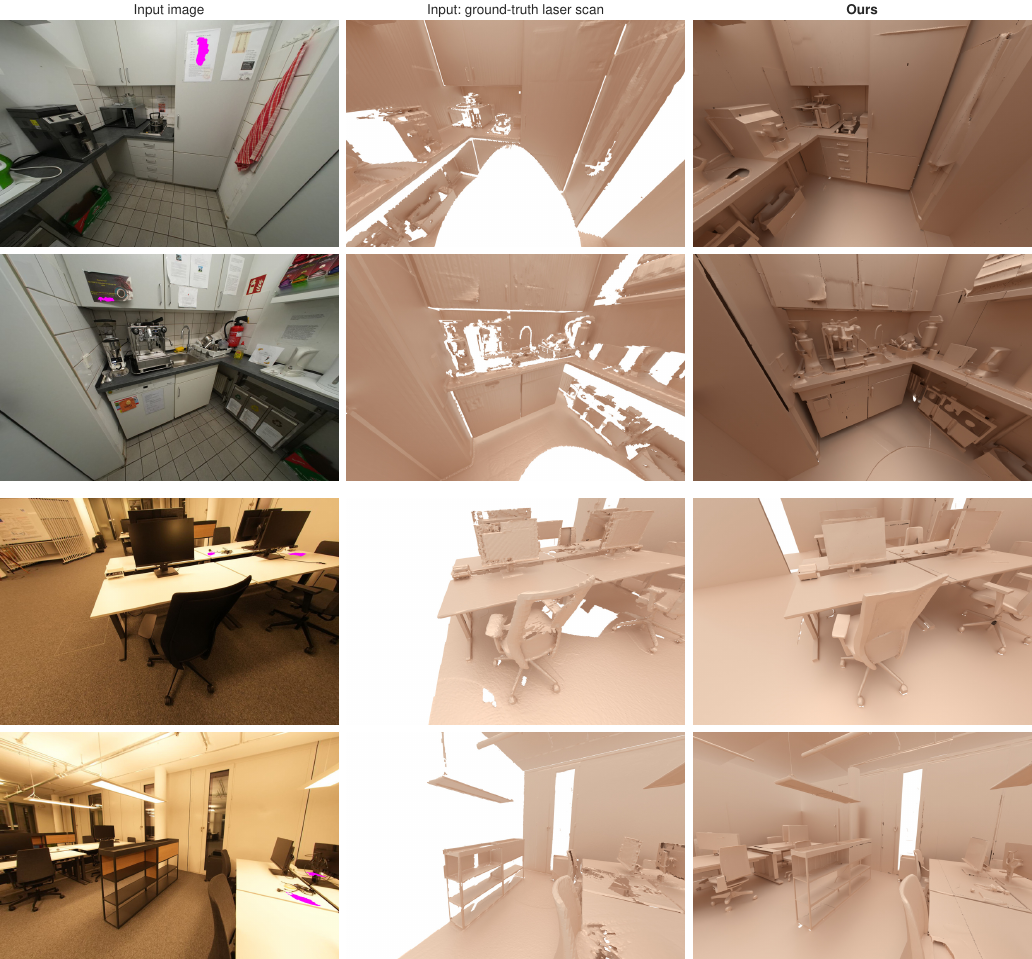}
\caption{\textbf{Completion of ground-truth laser scans.}
The ScanNet++ ground-truth laser scans with all stations still miss parts of the rooms (middle; white where the scan has no surface).
Our model completes them from the scan and 32 DSLR images (right).
Each row is rendered from the camera of one input image (left); per scan, the two input cameras that see the most completed surface.}
\label{fig:supp_full_scans}
\end{figure*}
\begin{figure*}[t]
\centering
\includegraphics{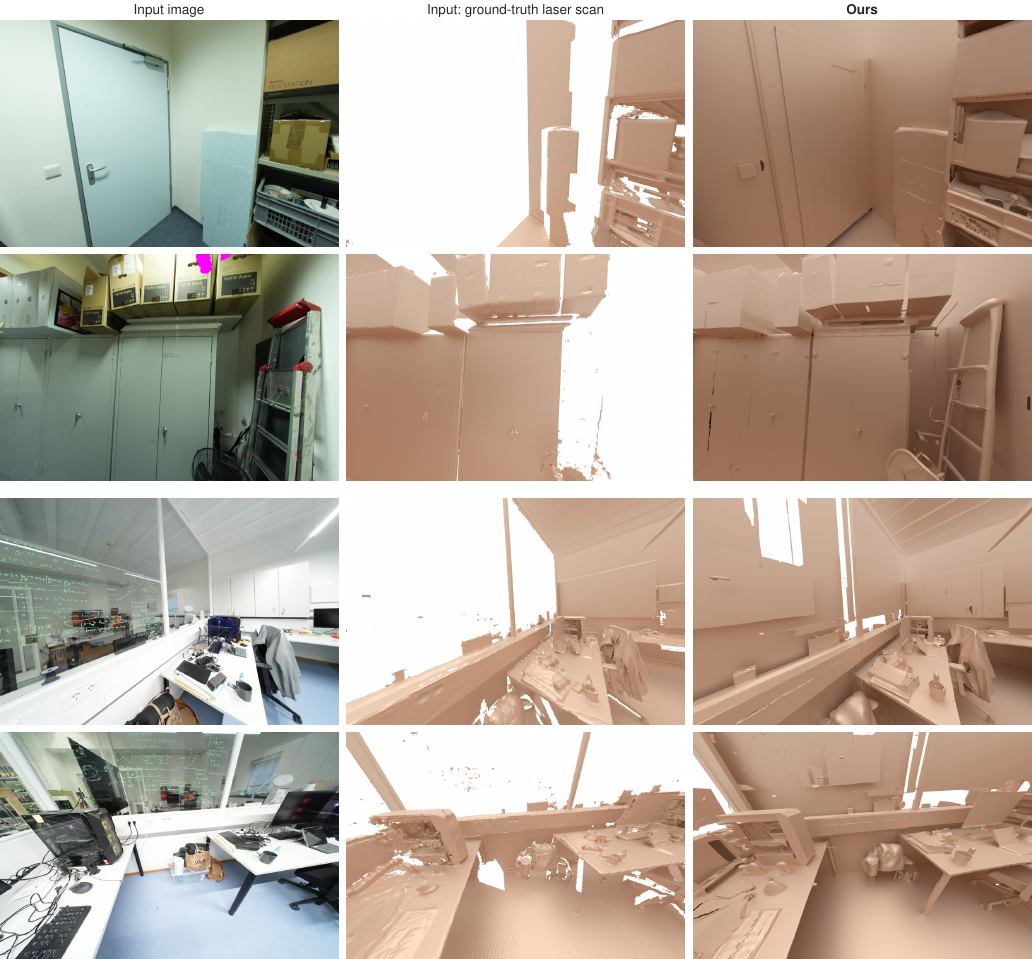}
\caption{\textbf{Completion of ground-truth laser scans}, continued from \cref{fig:supp_full_scans}.}
\label{fig:supp_full_scans_cont}
\end{figure*}
\begin{figure*}[t]
\centering
\includegraphics{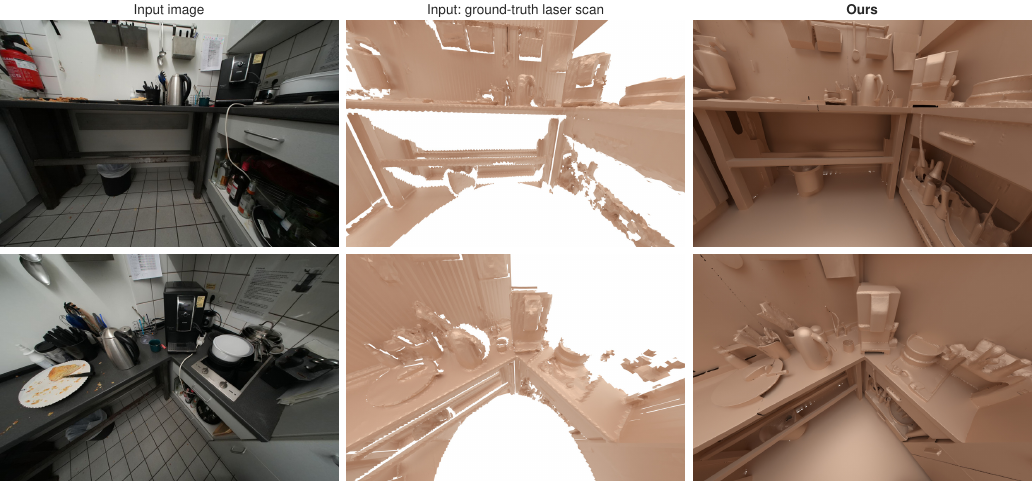}
\caption{\textbf{Completion of ground-truth laser scans}, continued from \cref{fig:supp_full_scans_cont}.}
\label{fig:supp_full_scans_cont2}
\end{figure*}

\paragraph{Completing ground-truth laser scans.}
Even with all stations, the laser scans that serve as ground truth miss parts of the rooms.
\Cref{fig:supp_full_scans,fig:supp_full_scans_cont,fig:supp_full_scans_cont2} show our completions of five such ScanNet++ scans from the scan with all stations and 32 DSLR images, with the settings of \cref{tab:laser_main}.
We picked them from the 15 scans with the largest unscanned share of the room volume.

\paragraph{Inference seeds.}
Since our method is generative, we repeat the inference of \cref{tab:laser_main} and \cref{tab:ablation} with two more seeds (\cref{tab:supp_seeds}).
In every seed, our method remains the best of its group in CD-L1 and in the F-score over the whole scene and in the unscanned regions, and every ablation in \cref{tab:supp_seeds} lowers the F-score over the whole scene and in the unscanned regions.

\begin{table}[t]
\centering
\caption{Mean $\pm$ standard deviation over the inference seeds 42 (as published), 43, and 44. Top: our method on the 41 laser scans of \cref{tab:laser_main}, whose baselines we do not rerun. Bottom: the retrained ablations of \cref{tab:ablation} on its 26 ScanNet++ scenes. CD-L1 and Edge CD-L1 in cm, F-score at 2\,cm and Edge F1 in \%. Bold: the best value in each block.}
\label{tab:supp_seeds}
\resizebox{\linewidth}{!}{%
\begin{tabular}{lccccc}
\toprule
 & CD-L1 $\downarrow$ & \multicolumn{4}{c}{F@2cm $\uparrow$} \\
\cmidrule(lr){3-6}
Method & (cm) & All & Scanned & Seen & Unseen \\
\midrule
Ours (scan only) & 2.68 $\pm$ 0.08 & 85.63 $\pm$ 0.05 & 96.73 $\pm$ 0.03 & 64.50 $\pm$ 0.34 & 49.22 $\pm$ 0.38 \\
Ours & \textbf{1.85 $\pm$ 0.02} & \textbf{87.77 $\pm$ 0.18} & \textbf{96.92 $\pm$ 0.04} & \textbf{74.67 $\pm$ 0.68} & \textbf{52.93 $\pm$ 0.41} \\
\bottomrule
\end{tabular}}

\vspace{6pt}
\resizebox{\linewidth}{!}{%
\begin{tabular}{lccccc}
\toprule
 & \multicolumn{3}{c}{F@2cm $\uparrow$} & Edge F1 $\uparrow$ & Edge CD-L1 $\downarrow$ \\
\cmidrule(lr){2-4}\cmidrule(lr){5-5}\cmidrule(lr){6-6}
Method & All & Scanned & Unscanned & Unscanned & Unscanned \\
\midrule
w/o sub-voxel aggregation in stage 1 & 88.88 $\pm$ 0.08 & \textbf{97.03 $\pm$ 0.06} & 74.42 $\pm$ 0.44 & 43.83 $\pm$ 0.15 & 5.61 $\pm$ 0.02 \\
w/o sub-voxel aggregation in stage 2 & 89.27 $\pm$ 0.16 & 96.95 $\pm$ 0.02 & 75.72 $\pm$ 0.51 & 43.08 $\pm$ 0.15 & 5.10 $\pm$ 0.07 \\
w/o both & 88.48 $\pm$ 0.06 & 96.96 $\pm$ 0.01 & 73.21 $\pm$ 0.36 & 41.54 $\pm$ 0.28 & 5.94 $\pm$ 0.02 \\
w/o observation evidence & 89.23 $\pm$ 0.06 & 96.76 $\pm$ 0.06 & 75.95 $\pm$ 0.13 & -- & -- \\
Full & \textbf{89.69 $\pm$ 0.07} & 97.02 $\pm$ 0.05 & \textbf{76.94 $\pm$ 0.39} & \textbf{45.52 $\pm$ 0.57} & \textbf{4.78 $\pm$ 0.12} \\
\bottomrule
\end{tabular}}
\end{table}

\paragraph{Sub-voxel sampling and features.}
The rows without sub-voxel aggregation in \cref{tab:ablation} remove the eight sub-voxel samples together with their features.
\Cref{tab:supp_centre} separates the two with models trained like Full that keep all features but take a single sample at the center of each voxel, in stage~1, in stage~2, or in both.
With the same features, the single center sample lowers the F-score in the unscanned regions and the Edge F1 in both stages, since the eight samples read the images at positions finer than a voxel.
In stage~1, the features account for most of the F-score gain in \cref{tab:ablation}; in stage~2, the sub-voxel sampling does.

\begin{table}[t]
\centering
\caption{Sub-voxel sampling \vs features on the 26 ScanNet++ scenes of \cref{tab:ablation}. Center sample: trained like Full with the same features, but one sample at the voxel center instead of eight sub-voxel samples. Full is rerun on the same type of GPU as the center-sample rows, a single GPU with 48\,GB VRAM per scene; the rows marked \cref{tab:ablation} are as published. F-score at 2\,cm and Edge F1 in \%, CD-L1 and Edge CD-L1 in cm; Edge metrics on the unscanned regions. Bold: the best value in each block.}
\label{tab:supp_centre}
\resizebox{\linewidth}{!}{%
\begin{tabular}{lcccccc}
\toprule
 & \multicolumn{3}{c}{F@2cm $\uparrow$} & CD-L1 $\downarrow$ & Edge F1 $\uparrow$ & Edge CD-L1 $\downarrow$ \\
\cmidrule(lr){2-4}
Method & All & Scanned & Unscanned & (cm) & Unscanned & Unscanned \\
\midrule
Full (\cref{tab:ablation}) & \textbf{89.77} & 96.96 & \textbf{77.39} & \textbf{0.97} & \textbf{44.86} & \textbf{4.67} \\
w/o sub-voxel aggregation in stage 1 (\cref{tab:ablation}) & 88.91 & \textbf{96.97} & 74.90 & 1.10 & 43.79 & 5.61 \\
w/o sub-voxel aggregation in stage 2 (\cref{tab:ablation}) & 89.43 & 96.96 & 76.21 & 0.99 & 42.96 & 5.05 \\
w/o both (\cref{tab:ablation}) & 88.54 & 96.95 & 73.62 & 1.12 & 41.40 & 5.96 \\
\midrule
Center sample in stage 1 & 89.68 & \textbf{96.95} & 77.03 & 1.00 & 44.43 & 5.02 \\
Center sample in stage 2 & 89.50 & 96.91 & 76.58 & 0.99 & 44.20 & 4.83 \\
Center sample in both & 89.40 & 96.94 & 76.27 & 1.02 & 43.31 & 5.21 \\
Full & \textbf{89.80} & 96.94 & \textbf{77.59} & \textbf{0.98} & \textbf{45.46} & \textbf{4.62} \\
\bottomrule
\end{tabular}}
\end{table}

%% file: sec/supp_tables.tex
\paragraph{Learned scan conditions.}
\Cref{tab:supp_laser_scan} compares our model on the 26 ScanNet++ scenes of \cref{tab:laser_main} with two settings without the learned scan conditions: completion from the images alone, and from the images with the scan added only through the hard constraint of \cref{eq:support}; for both, we also run the released GenRecon model in our pipeline.
With the learned scan conditions, our model is clearly better than both settings, in the scanned and in the unscanned regions.
The hard constraint only decides which voxels are generated, whereas the learned conditions also shape the geometry inside them.

\begin{table}[t]
\centering
\caption{Use of the laser scan by the final model of \cref{tab:laser_main} on its 26 ScanNet++ scenes: CD-L1 (cm) and F-score at 2\,cm (\%), means over scenes. Hard constraint: \cref{eq:support}. The bottom rows drop the scan conditions in both stages, as Ours (images only) on mobile RGB-D scans; their chunks still take their height range from the scan. GenRecon in our pipeline uses the released weights with our chunks, views, and merging. Bold: the best value in each block.}
\label{tab:supp_laser_scan}
\resizebox{\linewidth}{!}{%
\begin{tabular}{lcccc}
\toprule
 & CD-L1 $\downarrow$ & \multicolumn{3}{c}{F@2cm $\uparrow$} \\
\cmidrule(lr){3-5}
Method & (cm) & All & Scanned & Unscanned \\
\midrule
\multicolumn{5}{l}{\emph{Scan + images}} \\
Ours & \textbf{0.99} & \textbf{89.4} & \textbf{97.0} & \textbf{76.1} \\
Ours, inference seed 43 & 1.00 & 89.3 & \textbf{97.0} & 75.6 \\
w/o observation evidence & 1.02 & 89.0 & 96.8 & 74.9 \\
\midrule
\multicolumn{5}{l}{\emph{Without scan conditions}} \\
Ours, hard constraint only & \textbf{2.27} & \textbf{65.6} & \textbf{70.1} & \textbf{59.1} \\
GenRecon~\cite{genrecon} in our pipeline, hard constraint only & \textbf{2.27} & 64.5 & 68.9 & 57.8 \\
Ours (images only) & 3.60 & 53.2 & 51.6 & 55.9 \\
GenRecon in our pipeline (images only) & 3.32 & 52.3 & 51.1 & 54.7 \\
GenRecon, released pipeline (images only) & 3.86 & 40.1 & 38.8 & 42.8 \\
\bottomrule
\end{tabular}}
\end{table}

\paragraph{The hard constraint for every method.}
Our method applies the hard constraint of \cref{eq:support} to its support, while the baselines receive the scan only as input.
\Cref{tab:supp_constraint_all} therefore applies its mesh counterpart to every method of \cref{tab:laser_main}: we remove the predicted triangles in the space that the scan observed as empty and add the input scan mesh.
With the constraint, all methods perform alike in the scanned regions, since their meshes now contain the scan, while the unscanned regions change little compared with the gap to our method.
Our method remains the best in CD-L1 and in the F-score over the whole scene and in the unscanned regions.
As published, \ie, without the mesh constraint, it is still the best of its group in these F-scores and in CD-L1, except that Seen2Scene with oracle boxes and the constraint is 0.01\,cm lower in CD-L1 than our scan-only model.

\begin{table}[t]
\centering
\caption{Every method of \cref{tab:laser_main} with the mesh counterpart of the hard constraint (+ constraint): the predicted triangles in the space that the scan observed as empty are removed and the input scan mesh is added. CD-L1 (cm) and F-score at 2\,cm (\%), means over the 41 laser scans of \cref{tab:laser_main}; the rows without the constraint equal \cref{tab:laser_main}. Bold: the best value in each block.}
\label{tab:supp_constraint_all}
\resizebox{\linewidth}{!}{%
\begin{tabular}{lccccc}
\toprule
 & CD-L1 $\downarrow$ & \multicolumn{4}{c}{F@2cm $\uparrow$} \\
\cmidrule(lr){3-6}
 & & & & \multicolumn{2}{c}{Unscanned} \\
\cmidrule(lr){5-6}
Method & (cm) & All & Scanned & Seen & Unseen \\
\midrule
\multicolumn{6}{l}{\textit{Scan only}} \\
NKSR & 6.53 & 79.8 & 95.8 & 37.7 & 25.9 \\
\quad{}+ constraint & 6.23 & 82.4 & \textbf{98.3} & 38.7 & 27.7 \\
SG-NN & 5.13 & 77.4 & 93.2 & 38.6 & 23.8 \\
\quad{}+ constraint & 4.59 & 82.4 & 98.1 & 39.9 & 26.9 \\
Seen2Scene & 9.68 & 70.3 & 82.0 & 50.4 & 32.6 \\
\quad{}+ constraint & 3.61 & 82.9 & 97.1 & 52.5 & 34.6 \\
Seen2Scene + GT boxes & 9.12 & 70.2 & 79.7 & 55.9 & 38.2 \\
\quad{}+ constraint & 2.65 & 84.6 & 97.4 & 58.2 & 40.3 \\
Ours (scan only) & 2.66 & 85.6 & 96.7 & 64.3 & 49.2 \\
\quad{}+ constraint & \textbf{2.35} & \textbf{87.3} & 98.0 & \textbf{64.5} & \textbf{49.7} \\
\multicolumn{6}{l}{\textit{Scan + images}} \\
DN-Splatter & 8.46 & 70.7 & 89.0 & 32.0 & 18.9 \\
\quad{}+ constraint & 4.16 & 80.5 & \textbf{98.4} & 32.9 & 23.0 \\
MapAnything fusion & 3.01 & 82.9 & 97.7 & 54.2 & 27.3 \\
\quad{}+ constraint & 2.87 & 84.8 & 98.3 & 54.1 & 27.1 \\
MapAnything fusion + Seen2Scene & 7.97 & 71.8 & 82.6 & 56.2 & 36.2 \\
\quad{}+ constraint & 2.22 & 84.3 & 97.3 & 58.1 & 37.9 \\
MapAnything fusion + SG-NN & 3.44 & 74.0 & 89.1 & 43.9 & 26.8 \\
\quad{}+ constraint & 2.63 & 82.6 & 97.9 & 45.2 & 30.0 \\
GenRC & 10.70 & 60.1 & 76.5 & 18.4 & 15.4 \\
\quad{}+ constraint & 4.92 & 77.9 & 97.5 & 21.6 & 20.5 \\
Ours & 1.82 & 88.0 & 96.9 & 75.5 & 53.3 \\
\quad{}+ constraint & \textbf{1.51} & \textbf{89.8} & 98.2 & \textbf{75.7} & \textbf{53.7} \\
\bottomrule
\end{tabular}}
\end{table}

\paragraph{Results per dataset.}
\Cref{tab:supp_laser_datasets} splits \cref{tab:laser_main} into its 26 ScanNet++ and 15 ARKitScenes scans.
On both datasets, our method is the best of its group in CD-L1 and in the F-score over the whole scene and in the unscanned regions.

\begin{table}[t]
\centering
\caption{\Cref{tab:laser_main} per dataset: the 26 ScanNet++ scans (top) and the 15 ARKitScenes scans (bottom). CD-L1 in cm and F-score at 2\,cm in \%, means over scans.}
\label{tab:supp_laser_datasets}
\resizebox{\linewidth}{!}{%
\begin{tabular}{lccccc}
\toprule
 & CD-L1 $\downarrow$ & \multicolumn{4}{c}{F@2cm $\uparrow$} \\
\cmidrule(lr){3-6}
 & & & & \multicolumn{2}{c}{Unscanned} \\
\cmidrule(lr){5-6}
Method & (cm) & All & Scanned & Seen & Unseen \\
\midrule
\multicolumn{6}{l}{\textbf{ScanNet++, 26 scans}} \\
\multicolumn{6}{l}{\textit{Scan only}} \\
NKSR & 5.72 & 79.8 & 96.0 & 38.7 & 27.4 \\
SG-NN & 4.41 & 77.9 & 93.9 & 40.1 & 25.0 \\
Seen2Scene & 12.18 & 66.7 & 77.9 & 48.6 & 30.3 \\
Seen2Scene + GT boxes & 10.91 & 67.9 & 76.1 & 56.9 & 39.3 \\
Ours (scan only) & \textbf{2.13} & \textbf{86.1} & \textbf{96.7} & \textbf{66.8} & \textbf{49.3} \\
\multicolumn{6}{l}{\textit{Scan + images}} \\
DN-Splatter & 3.32 & 75.5 & 95.0 & 35.8 & 26.6 \\
MapAnything fusion & 1.31 & 84.0 & \textbf{97.9} & 59.0 & 33.9 \\
MapAnything fusion + Seen2Scene & 9.79 & 69.8 & 78.8 & 59.2 & 35.7 \\
MapAnything fusion + SG-NN & 2.21 & 74.2 & 88.8 & 46.4 & 28.4 \\
GenRC & 7.14 & 63.1 & 80.8 & 18.0 & 17.8 \\
Ours & \textbf{0.99} & \textbf{89.4} & 97.0 & \textbf{79.5} & \textbf{55.4} \\
\midrule
\multicolumn{6}{l}{\textbf{ARKitScenes, 15 scans}} \\
\multicolumn{6}{l}{\textit{Scan only}} \\
NKSR & 7.94 & 79.7 & 95.3 & 35.9 & 23.3 \\
SG-NN & 6.37 & 76.6 & 92.1 & 36.0 & 21.7 \\
Seen2Scene & 5.35 & 76.5 & 89.2 & 53.6 & 36.7 \\
Seen2Scene + GT boxes & 6.02 & 74.2 & 85.8 & 54.2 & 36.2 \\
Ours (scan only) & \textbf{3.58} & \textbf{84.7} & \textbf{96.8} & \textbf{60.0} & \textbf{49.0} \\
\multicolumn{6}{l}{\textit{Scan + images}} \\
DN-Splatter & 17.36 & 62.4 & 78.5 & 25.5 & 5.5 \\
MapAnything fusion & 5.97 & 81.1 & \textbf{97.3} & 45.8 & 15.8 \\
MapAnything fusion + Seen2Scene & 4.81 & 75.3 & 89.0 & 51.2 & 37.0 \\
MapAnything fusion + SG-NN & 5.57 & 73.7 & 89.7 & 39.4 & 23.9 \\
GenRC & 16.86 & 54.8 & 69.0 & 18.9 & 11.3 \\
Ours & \textbf{3.26} & \textbf{85.4} & 96.7 & \textbf{68.5} & \textbf{49.6} \\
\bottomrule
\end{tabular}}
\end{table}

\paragraph{Precision, recall, and thresholds.}
\Cref{tab:supp_laser_pr} gives the precision and recall at 2\,cm behind the F-scores of \cref{tab:laser_main}, and the F-score at 1, 2, and 5\,cm.
In each group, our method has the highest recall and is the best at every threshold, over the whole scene and in the unscanned regions; with images, it also has the highest precision in the unscanned regions.

\begin{table*}[t]
\centering
\caption{Precision and recall at 2\,cm, and F-score at 1, 2, and 5\,cm, over the whole scene (All) and in the unscanned regions, on the 41 laser scans of \cref{tab:laser_main} (\%, means over scans).}
\label{tab:supp_laser_pr}
\resizebox{\linewidth}{!}{%
\begin{tabular}{lcccccccccc}
\toprule
 & \multicolumn{2}{c}{All} & \multicolumn{2}{c}{Unscanned} & \multicolumn{3}{c}{F-score, All} & \multicolumn{3}{c}{F-score, Unscanned} \\
\cmidrule(lr){2-3} \cmidrule(lr){4-5} \cmidrule(lr){6-8} \cmidrule(lr){9-11}
Method & Precision & Recall & Precision & Recall & 1\,cm & 2\,cm & 5\,cm & 1\,cm & 2\,cm & 5\,cm \\
\midrule
\multicolumn{11}{l}{\textit{Scan only}} \\
NKSR & \textbf{91.5} & 71.4 & \textbf{68.9} & 24.5 & 72.6 & 79.8 & 85.9 & 24.0 & 35.3 & 52.9 \\
SG-NN & 86.8 & 70.5 & 58.1 & 27.0 & 67.9 & 77.4 & 86.7 & 20.6 & 36.0 & 59.3 \\
Seen2Scene & 80.6 & 63.8 & 60.5 & 38.2 & 58.6 & 70.3 & 79.7 & 32.0 & 45.9 & 62.6 \\
Seen2Scene + GT boxes & 81.6 & 62.6 & 65.2 & 43.6 & 57.1 & 70.2 & 80.7 & 35.0 & 51.4 & 70.1 \\
Ours (scan only) & 88.3 & \textbf{83.4} & 67.2 & \textbf{58.1} & \textbf{77.0} & \textbf{85.6} & \textbf{92.0} & \textbf{46.8} & \textbf{61.6} & \textbf{77.3} \\
\multicolumn{11}{l}{\textit{Scan + images}} \\
DN-Splatter & 80.2 & 64.6 & 38.7 & 25.0 & 63.9 & 70.7 & 79.0 & 17.1 & 29.5 & 50.5 \\
MapAnything fusion & 88.2 & 78.6 & 60.1 & 42.7 & 74.6 & 82.9 & 91.6 & 29.0 & 49.3 & 74.1 \\
MapAnything fusion + Seen2Scene & 79.0 & 67.0 & 58.6 & 47.1 & 57.9 & 71.8 & 83.7 & 32.6 & 51.8 & 74.4 \\
MapAnything fusion + SG-NN & 76.9 & 71.5 & 47.0 & 37.6 & 61.2 & 74.0 & 87.5 & 22.7 & 41.4 & 68.5 \\
GenRC & 70.3 & 53.3 & 27.7 & 13.5 & 53.6 & 60.1 & 70.1 & 8.8 & 17.7 & 37.3 \\
Ours & \textbf{88.4} & \textbf{87.6} & \textbf{71.6} & \textbf{69.8} & \textbf{77.7} & \textbf{88.0} & \textbf{95.3} & \textbf{51.6} & \textbf{70.5} & \textbf{87.4} \\
\bottomrule
\end{tabular}}
\end{table*}

\paragraph{Mobile RGB-D scans on ScanNet++.}
\Cref{tab:supp_rgbd_snpp} reports the 25 ScanNet++ scenes of \cref{tab:rgbd}, including baselines run only on them; depth and normal errors are means of per-scene input-view medians.

\begin{table}[t]
\centering
\caption{RGB-D scan completion from 32 iPhone frames on 25 ScanNet++ scenes, all methods with the cameras of our pipeline (means over scenes). F-score at 2\,cm (\%) of the whole scene and of the regions that the RGB-D scan observes (Scanned) or not (Unscanned); median depth error (cm) and median normal error (deg) at the input views, where the mesh covers them.}
\label{tab:supp_rgbd_snpp}
\resizebox{\linewidth}{!}{%
\begin{tabular}{lccccc}
\toprule
 & \multicolumn{3}{c}{F@2cm $\uparrow$} & Depth $\downarrow$ & Normal $\downarrow$ \\
\cmidrule(lr){2-4}
Method & All & Scanned & Unscanned & (cm) & (deg) \\
\midrule
Refined RGB-D scan                          & 58.2 & 74.8 & 14.7 & 2.14 & 11.2 \\
Screened Poisson~\cite{kazhdan2013screened}         & 57.8 & 73.9 & 16.5 & 2.21 & 10.7 \\
MapAnything fusion~\cite{keetha2026mapanything} & 53.5 & 68.3 & 17.3 & 2.53 & 11.9 \\
DA3 fusion~\cite{da3}                               & 50.2 & 62.2 & 21.2 & 2.88 & 11.2 \\
AGS-Mesh~\cite{ren2025agsmesh}                      & 56.0 & 72.7 & 14.6 & 2.14 & 8.6 \\
DN-Splatter~\cite{turkulainen2025dnsplatter}        & 58.0 & \textbf{75.4} & 14.3 & \textbf{2.06} & 12.0 \\
\midrule
RGB-D scan + SG-NN~\cite{dai2020sgnn}               & 53.7 & 66.1 & 27.1 & 3.36 & 9.0 \\
RGB-D scan + SPSG~\cite{dai2021spsg} & 53.5 & 65.6 & 29.1 & 3.78 & 11.7 \\
RGB-D scan + Seen2Scene~\cite{meng2026seen2scene}          & 59.2 & 70.8 & 37.3 & 2.37 & 7.9 \\
DN-Splatter + Seen2Scene                                   & 58.5 & 71.3 & 34.8 & 2.23 & 8.7 \\
GenRC~\cite{li2024genrc}                            & 51.6 & 66.1 & 20.7 & 2.99 & 13.0 \\
GenRecon~\cite{genrecon} (images only)              & 45.3 & 51.3 & 37.0 & 5.17 & 5.7 \\
Ours (images only) & 47.0 & 53.9 & 36.3 & 5.22 & 6.3 \\
\midrule
Ours & \textbf{62.9} & 71.3 & \textbf{51.6} & 2.46 & \textbf{5.0} \\
\bottomrule
\end{tabular}}
\end{table}

\paragraph{Failure cases.}
On the mobile scan of scene f3685d06a9, the ARKit poses are inconsistent: our bundle adjustment starts from a broken initialization and the placement rejects 12 of the 32 cameras.
Our method reaches 23.5 F@2cm and its image-only variant 24.6, against 55.3 for that variant with ground-truth cameras.
We keep the scene in the test set; without it, our method reaches 64.6 F@2cm and the strongest baseline, the RGB-D scan completed by Seen2Scene, 60.7.
Without images, the completion of unscanned regions is plausible but can differ from the real scene (blue boxes in \cref{fig:scan_images}); with images, this remains so where no image sees, in the Unseen regions, where every method scores lowest (\cref{tab:laser_main}).
On laser and mobile scans, the chunks are completed independently and merged per face, so neighboring chunks can disagree in the unscanned parts of their overlap, which can leave a visible seam.

\paragraph{Comparison with structure from motion.}
\Cref{tab:supp_ba_cameras} compares our bundle adjustment with the structure-from-motion stage of GGPT~\cite{chen2026ggpt}, COLMAP~\cite{schoenberger2016sfm}, and MP-SfM~\cite{pataki2025mpsfm} on 30 sets of 16 iPhone frames from 9 ScanNet++ scenes outside the test set, drawn among the frames whose LiDAR depth agrees with the laser scan, against the official cameras, which are accurate to a few tenths of a degree.
Our bundle adjustment has the lowest mean rotation error, the fewest sets above $2^\circ$, and the lowest translation error, also when it uses the LiDAR depth only for the scale, as GGPT does; COLMAP with SIFT features registers at most 6 of the 16 frames with its incremental mapper.

\begin{table}[t]
\centering
\caption{Cameras from 16 iPhone frames per set, against the official ScanNet++ cameras.
Rotation: relative rotation error over all frame pairs of a set (median per set), its mean and median over the sets, and the number of sets with a median above $2^\circ$; translation: relative translation error (median per set, mean over the sets).
Bottom: the 9 sets on which we ran MP-SfM, the first set of each scene.}
\label{tab:supp_ba_cameras}
\resizebox{\linewidth}{!}{%
\begin{tabular}{llcccc}
\toprule
 & & \multicolumn{3}{c}{Rotation ($^\circ$)} & Translation (cm) \\
\cmidrule(lr){3-5}\cmidrule(lr){6-6}
Method & Initialization & Mean $\downarrow$ & Median $\downarrow$ & Sets $>2^\circ$ $\downarrow$ & Mean $\downarrow$ \\
\midrule
\multicolumn{6}{l}{\emph{30 sets from 9 scenes}} \\
DA3 & -- & 1.24 & 0.93 & 3 & 5.5 \\
COLMAP, triangulation + BA & DA3 & 4.17 & 3.07 & 20 & 43.8 \\
GGPT, SfM stage & VGGT & 1.50 & 0.54 & 5 & 13.6 \\
GGPT, SfM stage & DA3 & 1.07 & \textbf{0.53} & 5 & 8.8 \\
Ours w/o LiDAR depth & DA3 & 0.82 & 0.57 & \textbf{2} & 4.3 \\
\midrule
Ours & DA3 & \textbf{0.77} & \textbf{0.53} & \textbf{2} & \textbf{3.2} \\
\midrule
\multicolumn{6}{l}{\emph{9 sets, the first of each scene}} \\
MP-SfM & -- & 33.01 & 1.16 & 3 & 74.2 \\
\midrule
Ours & DA3 & \textbf{0.53} & \textbf{0.44} & \textbf{0} & \textbf{2.2} \\
\bottomrule
\end{tabular}}
\end{table}

\paragraph{Mobile RGB-D pipeline ablations.}
\Cref{tab:rgbd_ablation} ablates the camera and depth steps of the mobile pipeline with the final model on 8 scenes.
Without bundle adjustment, \ie, with the drifting ARKit cameras, or without the placement (\cref{sec:method_loop}), the F-score over the whole scene drops most, since misplaced cameras misalign the fused scan and the image conditions.
Replacing PromptDA with the raw LiDAR depth, which has a much lower resolution, also lowers the F-score.
Applying the full laser-scan settings to mobile RGB-D scans lowers it as well, since the fused mobile scan is too inaccurate to serve as a hard constraint.
Without images, completion also drops, most in the unscanned regions, where the images show what the scan misses.

\paragraph{Registration to the ground truth.}
All mobile results are scored after one rigid transformation per scene from the ARKit frame to the laser ground truth, so the F-score at 2\,cm also measures registration error.
\Cref{tab:supp_registration} therefore also scores every method after aligning it to the official ScanNet++ cameras with a rigid fit of its own cameras.
Without placement, most of the drop in \cref{tab:rgbd_ablation} disappears, since it comes from misregistration; without bundle adjustment, the drop grows, since the ARKit cameras drift non-rigidly and no rigid fit removes this drift.

\begin{table}[t]
\centering
\caption{F-score at 2\,cm (\%) on mobile RGB-D scans as evaluated and after aligning each method to the official ScanNet++ cameras by a rigid fit of its cameras, an analysis with ground-truth cameras. Top: the 25 test scenes (\cref{tab:supp_rgbd_snpp}; raw RGB-D fusion: its ScanNet++ scenes in \cref{tab:rgbd}), with raw RGB-D fusion aligned by its ARKit cameras and all other methods by our cameras. Bottom: the 8 scenes of \cref{tab:rgbd_ablation}, each variant aligned by its own cameras.}
\label{tab:supp_registration}
\resizebox{\linewidth}{!}{%
\begin{tabular}{lcccccc}
\toprule
 & \multicolumn{3}{c}{As evaluated} & \multicolumn{3}{c}{Aligned} \\
\cmidrule(lr){2-4}\cmidrule(lr){5-7}
Method & All & Scanned & Unscanned & All & Scanned & Unscanned \\
\midrule
\multicolumn{7}{l}{\emph{25 test scenes}} \\
Raw RGB-D fusion & 37.6 & 47.8 & 13.4 & 39.7 & 50.7 & 13.5 \\
Refined RGB-D scan & 58.2 & 74.8 & 14.7 & 62.8 & 80.8 & 15.5 \\
Screened Poisson & 57.8 & 73.9 & 16.5 & 62.3 & 79.7 & 17.1 \\
MapAnything fusion & 53.5 & 68.3 & 17.3 & 57.1 & 72.8 & 18.1 \\
DA3 fusion & 50.2 & 62.2 & 21.2 & 53.9 & 67.0 & 22.2 \\
AGS-Mesh & 56.0 & 72.7 & 14.6 & 60.8 & 78.9 & 15.5 \\
DN-Splatter & 58.0 & \textbf{75.4} & 14.3 & 62.7 & \textbf{81.4} & 15.0 \\
RGB-D scan + SG-NN & 53.7 & 66.1 & 27.1 & 58.0 & 71.6 & 29.0 \\
RGB-D scan + SPSG & 53.5 & 65.6 & 29.1 & 57.6 & 70.9 & 31.0 \\
RGB-D scan + Seen2Scene & 59.2 & 70.8 & 37.3 & 63.5 & 76.2 & 39.7 \\
DN-Splatter + Seen2Scene & 58.5 & 71.3 & 34.8 & 62.4 & 76.4 & 36.3 \\
GenRC & 51.6 & 66.1 & 20.7 & 55.3 & 71.2 & 21.8 \\
GenRecon (images only) & 45.3 & 51.3 & 37.0 & 47.3 & 53.9 & 38.4 \\
Ours (images only) & 47.0 & 53.9 & 36.3 & 49.1 & 56.8 & 37.3 \\
Ours & \textbf{62.9} & 71.3 & \textbf{51.6} & \textbf{67.1} & 76.4 & \textbf{54.9} \\
\midrule
\multicolumn{7}{l}{\emph{8 ablation scenes}} \\
w/o bundle adjustment & 48.7 & 51.6 & 45.0 & 49.6 & 53.7 & 42.9 \\
w/o placement & 50.1 & 53.6 & 44.0 & 64.2 & 72.3 & 51.0 \\
Ours & \textbf{60.6} & \textbf{68.4} & \textbf{48.3} & \textbf{67.0} & \textbf{75.4} & \textbf{53.4} \\
\bottomrule
\end{tabular}}
\end{table}

\paragraph{Runtime.}
\Cref{tab:supp_runtime} reports the time from a mobile capture to the completed mesh; on these scenes, our model uses at most 21.7\,GiB of GPU memory per process.
On laser scans, completing a ScanNet++ scene with 6, 8, or 12 chunks takes 7.8, 9.3, or 10.4\,min on a single GPU with 48\,GB VRAM, with at most 10.9\,GiB per process, counting the input preparation but not the fusion of the laser stations into the input scan.

\begin{table}[t]
\centering
\caption{Runtime from mobile capture to mesh (min) on a single GPU with 48\,GB VRAM for three test scenes with 4, 10, and 25 chunks. Every timed row includes the front end that all methods share; its bundle adjustment runs on the CPU and takes 23--29\,min regardless of the scene size, since every capture has 32 frames. Bold: the fastest method in each block.}
\label{tab:supp_runtime}
\resizebox{\linewidth}{!}{%
\begin{tabular}{lcccc}
\toprule
Method & 825d228aec & 3864514494 & 09c1414f1b & Mean \\
\midrule
Shared front end                    & 37.8 & 31.8 & 33.8 & 34.5 \\
Refined RGB-D scan          & 38.6 & \textbf{32.7} & 34.9 & \textbf{35.4} \\
Screened Poisson                    & 40.7 & 33.1 & 37.3 & 37.1 \\
MapAnything fusion                  & 38.8 & 33.0 & \textbf{34.8} & 35.5 \\
DA3 fusion                          & \textbf{38.5} & \textbf{32.7} & 35.0 & \textbf{35.4} \\
AGS-Mesh                            & 118.8 & 124.1 & 125.8 & 122.9 \\
DN-Splatter                         & 221.5 & 216.4 & 216.8 & 218.2 \\
\midrule
RGB-D scan + SG-NN                  & \textbf{38.9} & \textbf{33.1} & \textbf{36.5} & \textbf{36.2} \\
RGB-D scan + Seen2Scene                    & 49.6 & 53.2 & 117.0 & 73.3 \\
DN-Splatter + Seen2Scene                   & 231.6 & 233.9 & 299.3 & 254.9 \\
GenRC                               & 122.3 & 119.9 & 141.0 & 127.7 \\
GenRecon (images only)              & 42.4 & 42.1 & 51.6 & 45.4 \\
Ours (images only) & 43.2 & 43.2 & 58.9 & 48.4 \\
\midrule
Ours & 45.6 & 45.7 & 64.4 & 51.9 \\
\bottomrule
\end{tabular}}
\end{table}